\documentclass{article}
\usepackage{microtype}
\usepackage{graphicx}
\usepackage{subcaption}
\usepackage{booktabs}
\usepackage{multirow}
\usepackage{xcolor}
\usepackage{colortbl}
\usepackage{hyperref}

\usepackage[preprint]{icml2027}
\makeatletter
\renewcommand{\Notice@String}{}
\renewcommand{\printAffiliationsAndNotice}[1]{\global\icml@noticeprintedtrue%
  \stepcounter{@affiliationcounter}%
  {\let\thefootnote\relax\footnotetext{\hspace*{-\footnotesep}#1%
      \forloop{@affilnum}{1}{\value{@affilnum} < \value{@affiliationcounter}}{%
        \textsuperscript{\arabic{@affilnum}}\csname @affilname\the@affilnum\endcsname\ }}}}
\makeatother
\usepackage{amsmath}
\usepackage{amssymb}
\usepackage{amsthm}
\usepackage{tikz}
\usetikzlibrary{arrows.meta,positioning,shapes.geometric,fit,calc}
\usepackage{enumitem}
\usepackage[skins]{tcolorbox}
\newtcolorbox{findingbox}{enhanced,colback=oursrow!55,colframe=black!45,boxrule=0.4pt,arc=2.5pt,left=4pt,right=4pt,top=2pt,bottom=2pt,fontupper=\itshape\small,before skip=4pt,after skip=5pt}

\newsavebox{\fitbox}
\newenvironment{fittab}{\begin{lrbox}{\fitbox}}{\end{lrbox}\ifdim\wd\fitbox>\linewidth\resizebox{\linewidth}{!}{\usebox{\fitbox}}\else\usebox{\fitbox}\fi}
\theoremstyle{plain}
\newtheorem{theorem}{Theorem}
\newtheorem{proposition}{Proposition}
\newtheorem{lemma}{Lemma}
\theoremstyle{remark}
\newtheorem{remark}{Remark}
\newcommand{\E}{\mathbb{E}}
\newcommand{\ds}[1]{\textit{#1}}
\usepackage{placeins}
\definecolor{oursrow}{RGB}{230,239,249}
\definecolor{headrow}{RGB}{244,240,232}
\arrayrulecolor{black!75}
\setlist{leftmargin=12pt}

\icmltitlerunning{CALICO: Why Planning Agents Become Overconfident When Composing Heterogeneous World Models}

\begin{document}

\twocolumn[
  \icmltitle{CALICO: Why Planning Agents Become Overconfident\texorpdfstring{\\}{ }When Composing Heterogeneous World Models}
  \icmlsetsymbol{equal}{*}
  \icmlsetsymbol{corr}{\dag}
  \begin{icmlauthorlist}
    \icmlauthor{Hengjie Xie}{equal,hust}
    \icmlauthor{Qiang Chen}{equal,hkust}
    \icmlauthor{Hui Liu}{corr,hust}
    \icmlauthor{Yi Xu}{unsw}
    \icmlauthor{Hao Guo}{csu}
    \icmlauthor{Xiu Su}{csu}
    \icmlauthor{Yi Chen}{corr,hkust}
  \end{icmlauthorlist}
  \icmlaffiliation{hust}{Huazhong University of Science and Technology, Wuhan, China}
  \icmlaffiliation{hkust}{The Hong Kong University of Science and Technology, Hong Kong, China}
  \icmlaffiliation{unsw}{University of New South Wales, Sydney, Australia}
  \icmlaffiliation{csu}{Central South University, Changsha, China}
  \icmlkeywords{world models, model composition, planning under uncertainty, calibration}
  \vskip 0.3in
]
\printAffiliationsAndNotice{\icmlEqualContribution\textsuperscript{\dag}Corresponding author }

\begin{abstract}
The real world involves many mechanisms that are difficult for a single world model to capture comprehensively. Consequently, planning agents increasingly compose separately trained heterogeneous world models, each specialising in a different mechanism. However, composing these models through point predictions makes the planner overconfident. Point predictions ignore the residual errors that remain even between accurate models, so search selects exactly the plans whose failure risk is most underestimated. We propose pairwise-\textbf{cali}brated distributional \textbf{co}mposition (CALICO), which composes error distributions instead of point predictions. It calibrates the error of each connection from pairwise data alone. By propagating these errors through the frozen experts, it predicts each plan's expected return and failure probability. Thus, its risk estimates include these residual errors, so search no longer favours underestimated plans and regret grows only logarithmically in the number of candidates. Experiments on simulated composites and real production-line and wind-farm data show that it largely removes overconfidence and lowers regret on every data set. Code is available at \url{https://github.com/Nihe404/CALICO}.
\end{abstract}

\section{Introduction}\label{sec:intro}
Agents increasingly plan with several world models at once, each modelling one mechanism \citep{ajay2023hip,piriyakulkij2025poe}. These world models are heterogeneous. They range from neural networks to programs \citep{tang2024worldcoder} and language models \citep{hao2023rap}. Each is trained separately and uses its own representation. Therefore, they are typically connected through learned interfaces \citep{alayrac2022flamingo,liu2023llava}. The interaction of several mechanisms often determines the outcomes that matter to an agent, such as a bridge collapse \citep{cebon1999handbook} or a voltage violation \citep{clementnyns2010impact}. Therefore, predicting these outcomes requires data that connect different mechanisms. In practice, the available data are mostly \emph{pairwise}. Each record captures the relationship between a driving mechanism and the mechanism it influences. Joint data record all mechanisms in the same run and would capture these interactions directly but are rarely available.

Existing approaches either rely on joint data or assume that a good interface suffices to compose models. The former train a single world model on joint data and plan in its latent space \citep{ha2018worldmodels}, an approach that scales to many domains \citep{hafner2023dreamerv3} and supports tree search \citep{schrittwieser2020muzero}. Model-based reinforcement learning controls the bias of such models with ensembles \citep{chua2018pets} or pessimism \citep{yu2020mopo}. The latter combine several models, either retrieving and mixing world models \citep{yoo2025wormi,jang2026tmow} or fusing models of different kinds \citep{yu2025mowm}. Model stitching \citep{bansal2021stitching} and modular world models \citep{zhang2026bricks,song2026causalcompose} take the same view. All of them treat the interface as the bottleneck. They assume that the composed model is accurate once each model receives its input in the right form.

\begin{figure}[t]
\centering
\begin{subfigure}[t]{\linewidth}\centering\includegraphics[width=\linewidth]{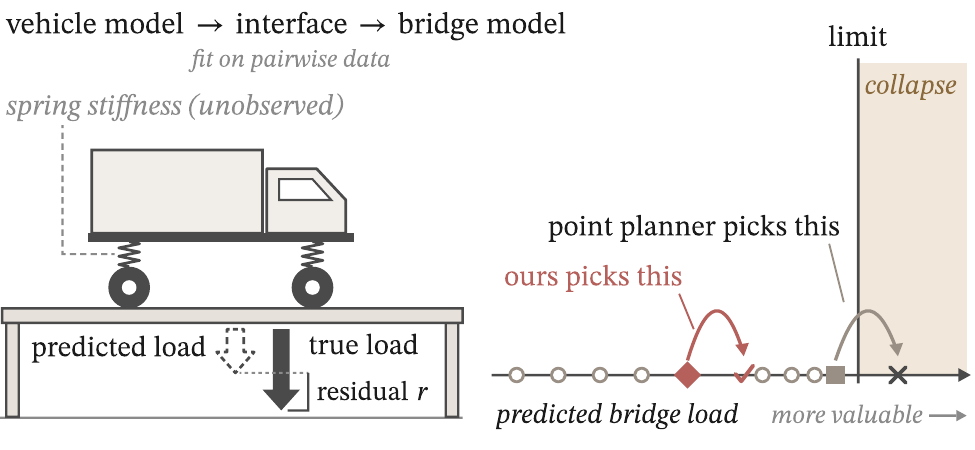}\caption{Illustration.}\label{fig:motiv_a}\end{subfigure}\\[2pt]
\begin{subfigure}[t]{\linewidth}\centering\includegraphics[width=\linewidth]{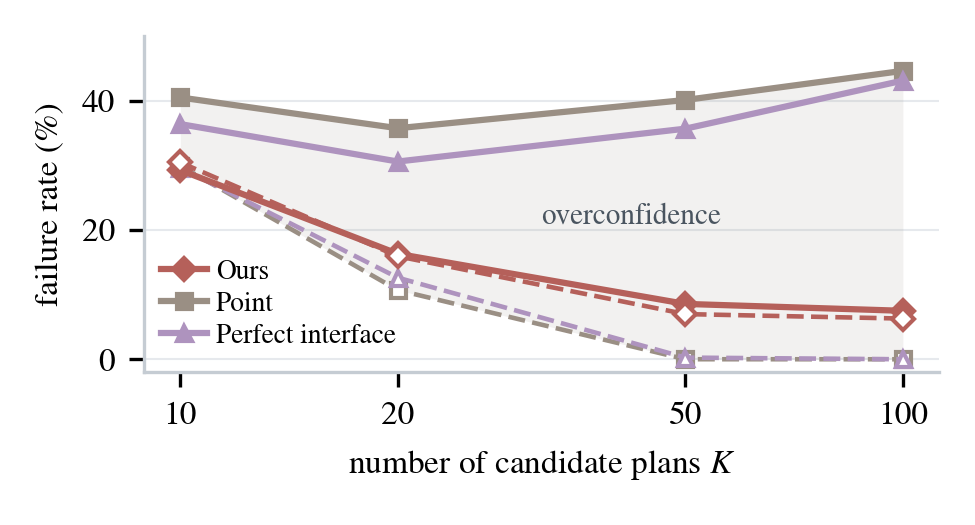}\caption{Real wind farm.}\label{fig:motiv_b}\end{subfigure}
\caption{Overconfidence of composed world models. (a) An interface fitted on pairwise data connects two frozen experts, but the bridge's response also depends on the vehicle's spring stiffness, which no expert observes. Search over point predictions picks a plan just below the limit, whereas composing the calibrated error picks a plan with margin. (b) Predicted (dashed) and realised (solid) failure rate of the plan each method chooses on four Kelmarsh turbine pairs, against the number of candidate plans $K$.}\label{fig:motivation}
\end{figure}

However, treating the interface as the bottleneck leaves the composed world model overconfident as soon as a planner searches. The cause lies in hidden factors that affect the outcome but that no expert measures or models. A vehicle's spring stiffness, for instance, changes the load on a bridge but is recorded by neither the vehicle model nor the bridge model \citep{cebon1999handbook}. An interface sees only the upstream prediction and cannot recover such a factor, so an error, which we call the residual, remains at each connection even when the interface is perfect. Common uncertainty estimates do not capture this residual. Ensembles \citep{lakshminarayanan2017ensembles,chua2018pets} estimate uncertainty from the disagreement between models. This disagreement shrinks as pairwise data grow, but the residual does not. Calibrating each expert separately \citep{kuleshov2018calibrated} ignores the error that arises at the connections between experts. Models trained end to end on joint data \citep{hafner2023dreamerv3}, the first line of work, could capture it, but such data are rarely available. Search pushes plans towards the predicted feasibility limit, where the most rewarding plans lie and where a small residual suffices to make a plan infeasible. An agent that chains the experts' point predictions therefore chooses exactly the plans whose failure risk is most underestimated (Figure~\ref{fig:motiv_a}). This overconfidence grows as the search considers more candidate plans (Figure~\ref{fig:motiv_b}). Therefore, a composed heterogeneous world model does not need a better interface but calibrated error estimates obtained from pairwise data alone.

To close this gap, we propose pairwise-\textbf{cali}brated distributional \textbf{co}mposition (CALICO), which composes error distributions instead of point predictions. CALICO calibrates the error distribution of each connection on the pairwise data that train its interface \citep{lei2018distribution}. It then propagates these errors through the frozen experts with Monte Carlo rollouts and scores each plan by its expected return and failure probability. Because these scores include the residual, plans near feasibility limits receive the failure risk that point predictions miss, so search no longer mistakes them for safe ones. Thus, the composed world model stays calibrated without joint data or changing any expert. Our contributions are as follows.
\begin{itemize}
\item We identify that composing separately trained heterogeneous world models makes search overconfident, and we analyse this failure theoretically.
\item We address this failure with CALICO, which composes calibrated error distributions through frozen experts using pairwise data alone, and show that its regret grows only logarithmically in the number of candidates.
\item We demonstrate the effectiveness of CALICO on ten simulated and real data sets with heterogeneous experts, and show that it also helps LLM agents plan.
\end{itemize}

\begin{figure*}[t]
\centering
\includegraphics[width=\textwidth]{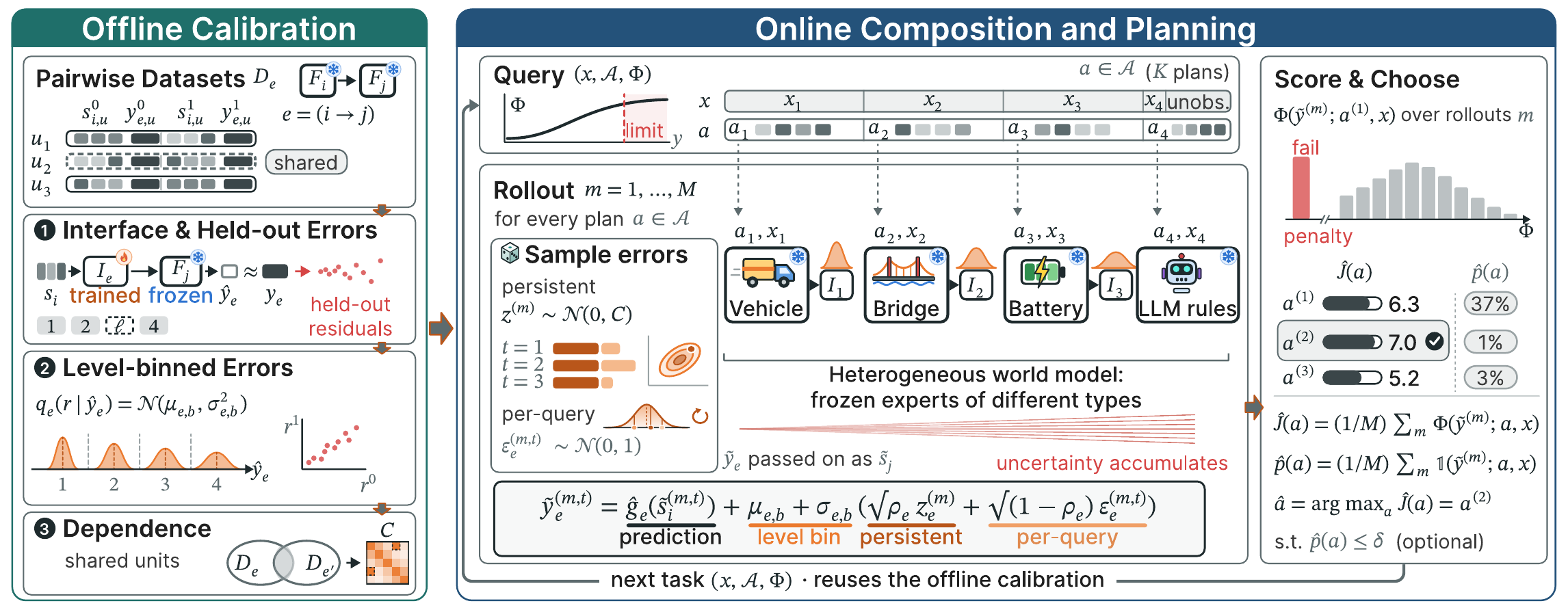}
\caption{Pairwise-calibrated distributional composition. Offline, each connection's pairwise datasets train its interface and give its held-out errors, their level-binned distribution, persistence and dependence. Online, Monte Carlo rollouts through the frozen heterogeneous experts, each reading its own part of the plan and context, propagate sampled errors. Each plan $a^{(k)}\in\mathcal A$ is scored by its expected return, which already accounts for failures, and its failure probability is reported alongside. The same calibration is reused for every new task.}\label{fig:method}
\end{figure*}

\section{Related Work}\label{sec:related}
\paragraph{Learned and composed world models.} World models learned from pixels or states support planning in latent space \citep{ha2018worldmodels,hafner2019planet,hafner2023dreamerv3,bruce2024genie}. Several systems combine more than one model. They retrieve and mix world models \citep{yoo2025wormi,jang2026musix}, fuse latent and pixel models \citep{yu2025mowm}, compose language, video and action models \citep{ajay2023hip}, or connect modules through latent or causal interfaces \citep{zhang2026bricks,song2026causalcompose}. Modular networks instead train their modules jointly inside one model \citep{andreas2016nmn,goyal2021rim}. LLM agents can also call world models as tools but often fail to use them well \citep{qian2026foresight}. Vision-language models join frozen networks through a small trained projector \citep{alayrac2022flamingo,liu2023llava}, the pattern our interfaces follow. These works compose predictions or train the modules jointly, whereas we compose the calibrated error of each connection between separately trained experts.

\paragraph{Uncertainty and bias in model-based planning.} Model error compounds over rollouts \citep{venkatraman2015multistep,lambert2020mismatch}. Model-based reinforcement learning counters it with ensembles \citep{chua2018pets,janner2019mbpo}, Gaussian processes \citep{deisenroth2011pilco}, pessimism \citep{yu2020mopo,kidambi2020morel} or value-aware objectives \citep{farahmand2017vaml}. Bayesian deep learning separates epistemic from aleatoric uncertainty \citep{gal2016dropout,kendall2017uncertainties}, and predictive distributions can be calibrated for classifiers, regressors and under shift \citep{guo2017calibration,kuleshov2018calibrated,ovadia2019trust}. All of these concern one model. The error that decides our plans arises between models, so a composite of individually calibrated models can still be overconfident.

\paragraph{From predictions to decisions.} Selecting the best of many noisy estimates biases the chosen value upward. This is the optimizer's curse \citep{capen1971competitive,smith2006curse}, known in reinforcement learning as overestimation \citep{thrun1993overestimation,vanhasselt2010double}. Decision-focused learning trains predictors for the downstream optimisation \citep{donti2017taskbased,elmachtoub2022spo}, and robust optimisation guards against uncertainty sets \citep{bental2009robust}. Risk-sensitive and chance-constrained planners optimise a tail risk or bound the failure probability \citep{chow2015cvar,blackmore2011chance}, but assume a correct predictive distribution. Conformal methods give coverage and risk control from held-out outcomes \citep{vovk2005algorithmic,lei2018distribution,angelopoulos2023conformal,lekeufack2024cdt}. These approaches need held-out outcomes of the composite problem. We have only pairwise data, so we calibrate each connection and compose them through the frozen experts.

\paragraph{Calibrating coupled systems from partial data.} Bayesian calibration adds model-discrepancy terms to simulators \citep{kennedy2001calibration}, and multidisciplinary analysis propagates uncertainty through coupled engineering models \citep{sankararaman2012mda,subramanian2020coupled}. Recent work propagates discrepancies through composite systems \citep{reeb2023composite} or calibrates cascades of predictive modules \citep{gong2023cascaded}, but both evaluate predictions for given inputs and do not consider a planner that searches over them. Causal data fusion combines experiments that observe overlapping subsets of variables \citep{bareinboim2016fusion,tsamardinos2012integrative,triantafillou2015overlapping,mooij2020jci}, and causal abstraction studies when models at different levels agree \citep{rubenstein2017causal,geiger2022iit}. We bring this perspective to planning, show that search exploits exactly the error each pairwise dataset reveals, and identify the joint error distribution from pairwise datasets that share units.

\section{Problem Setting and Analysis}\label{sec:theory}
\paragraph{Problem formulation.} We consider composed world models: separately trained, frozen world models $F_k$, which we call experts, each trained on local data in its own native representation, are connected into an expert graph $G=(V,E)$. The nodes are the experts, and an edge $e=(i\to j)$, given by the structure of the system, states that the prediction of $F_i$ is an input of $F_j$. A task is a context $x$ and a finite set $\mathcal A$ of $K$ candidate plans $a\in\mathcal A$. Each expert $F_j$ reads the predictions of its upstream experts, its components $a_j$ of the plan and its part $x_j$ of the context,
\begin{equation}\label{eq:expert}
s_j=F_j\big((s_i)_{(i\to j)\in E};\ a_j,\ x_j\big).
\end{equation}
An expert without upstream experts reads only $a_j$ and $x_j$, and part of $x$ is observed by no expert. For each edge $e=(i\to j)$, $y_e$ denotes the true value of the target that $F_j$ predicts. The bounded return $R(a)=\Phi(\mathbf y;a,x)$ of plan $a$ is determined by these true values $\mathbf y=(y_e)_{e\in E}$ and may contain thresholds. For each edge $e$ we have only a pairwise dataset that records the prediction of $F_i$ and $y_e$, and each unit can be tested under two interventions. The prediction error of edge $e$, after a learned interface maps the prediction of $F_i$ to the input of $F_j$, is its residual $r_e$. Given the expert graph, the pairwise datasets and a query $(x,\mathcal A,\Phi)$, our goal is a predictive distribution of $R(a)$ for every plan, from which the expected return, the failure probability and the chosen plan follow. The framework is shown in Figure~\ref{fig:method} and its pseudocode in Algorithm~\ref{alg} (Appendix~\ref{app:alg}).

\begin{theorem}[Threshold inconsistency]\label{thm:point}
If plan $a$ with value $v(a)=v_0-\kappa\,m(a)$ succeeds iff its predicted margin satisfies $m(a)+r\ge0$, and the margins are dense near $0$, the point planner earns $J(\hat a_{\mathrm{pt}})\lesssim v_0/2$, whereas the Bayes planner earns $\max_aJ(a)\gtrsim(v_0-2\kappa\sigma)\Pr(r\ge-2\sigma)$, where $\sigma$ is the residual scale.
\end{theorem}
Unmeasured per-unit factors and imperfect experts keep $\sigma$ above zero, so a better interface cannot close the gap between the two planners. Composing the error distributions closes it under the conditions of Theorem~\ref{thm:pairwise}.

\begin{theorem}[Finite-sample regret]\label{thm:finite}
If the residuals are Gaussian, independent of the state and across queries and edges, then with $n_e$ held-out residuals and at most $T_e$ queries per rollout on edge $e$, $K$ plans and $M$ rollouts each, with high probability
\[
\max_aJ(a)\!-\!J(\hat a)=O\big(\textstyle\sum_eT_e\sqrt{\log|E|/n_e}\!+\!\sqrt{\log K/M}\big).
\]
\end{theorem}

\begin{proposition}[Disagreement is blind to the connection error]\label{prop:disagree}
For a bootstrap ensemble fitted on $n$ pairwise records, the disagreement satisfies $\sup_sD_n(s)=O_P(n^{-1/2})$ whereas the residual variance $\hat\sigma_n^2\to\sigma^2>0$, so a fixed disagreement penalty converges to the point planner.
\end{proposition}

\paragraph{Dependent connections.} If a hidden unit property drives several edges, $r_{e,u}=\mu_e+\lambda_ez_u+\epsilon_{e,u}$. Let $H$ join two edges whose pairwise datasets share units.
\begin{proposition}[Identifiability from overlapping pairwise datasets]\label{prop:ident}
If $H$ is connected and has an odd cycle, the joint error distribution is identified from the pairwise data. If the pairwise datasets share no units, every planner incurs regret on some task.
\end{proposition}
Further analysis and all proofs are in Appendix~\ref{app:proofs}.

\section{Methodology}\label{sec:method}

\paragraph{Pairwise data collection.} Each edge $e=(i\to j)$ of $G$ comes with a pairwise dataset
\begin{equation}\label{eq:data}
\mathcal D_e=\big\{(s^c_{i,u},\,y^c_{e,u}) : u\in\mathcal U_e,\ c\in\{0,1\}\big\},
\end{equation}
in which $\mathcal U_e$ is the set of experimental units of edge $e$, such as the vehicles driven over a bridge. Each unit $u$ has its own context $x_u$. For $c=0$, $F_i$ reads its part of the plan, $a_i$, drawn at random, and for $c=1$ the context $x_u$ is kept and exactly one component of $a_i$ is changed, so every unit contributes two records. $s^c_{i,u}$ is the prediction vector of $F_i$ for unit $u$ in test $c$. $y^c_{e,u}$ is the true value of $F_j$.

\paragraph{Interface training.} The experts are trained separately, so the prediction $s_i$ of $F_i$ usually differs from the input that $F_j$ expects in dimension and meaning and cannot be fed to $F_j$ directly. We therefore place on each edge an interface $I_e$ (a two-layer MLP) that maps $s_i$ to the input of $F_j$, giving the edge prediction $\hat g_e(s_i)=F_j(I_e(s_i);a_j,x_j)$. We fit $I_e$ on $\mathcal D_e$ with $F_j$ frozen:
\begin{equation}\label{eq:iface}
I_e=\arg\min_{I}\sum_{(s_i,\,y_e)\in\mathcal D_e}\big(F_j(I(s_i);a_j,x_j)-y_e\big)^2.
\end{equation}

\paragraph{Residual cross-fitting.} Even a well-trained interface does not make $\hat g_e(s_i)$ equal to $y_e$, since $y_e$ also depends on factors absent from $s_i$. We estimate this error with held-out residuals. The units $\mathcal U_e$ are split into four folds, and an interface $I_e^{(-\ell)}$ trained on the other folds predicts fold $\ell$,
\begin{equation}\label{eq:resid}
r^c_{e,u}=y^c_{e,u}-F_j\big(I_e^{(-\ell(u))}(s^c_{i,u});a_j,x_j\big),
\end{equation}
where $\ell(u)$ is the fold of unit $u$. Repeating this for each of the four folds gives every unit a held-out residual.

\begin{figure*}[t]
\centering
\begin{subfigure}[t]{0.2548\textwidth}\centering\includegraphics[width=\linewidth]{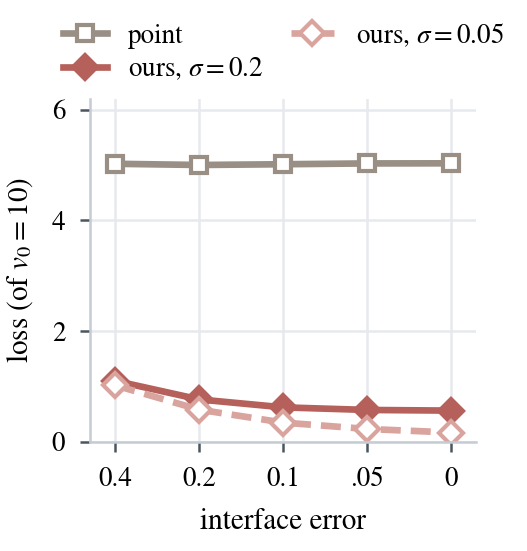}\caption{Loss vs.\ interface error.}\label{fig:thm1}\end{subfigure}\hfill
\begin{subfigure}[t]{0.2465\textwidth}\centering\includegraphics[width=\linewidth]{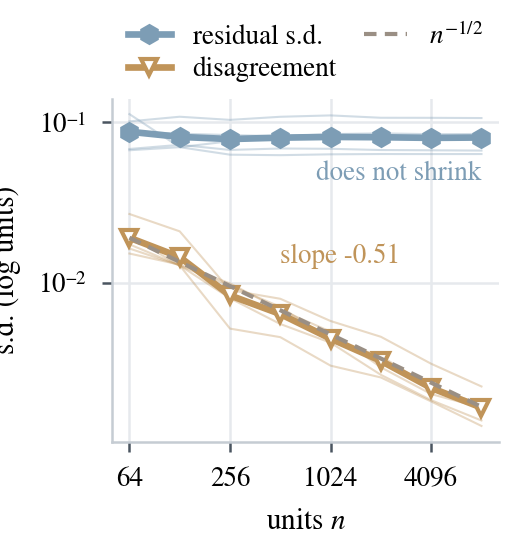}\caption{Disagreement vs.\ residual.}\label{fig:disagree}\end{subfigure}\hfill
\begin{subfigure}[t]{0.2393\textwidth}\centering\includegraphics[width=\linewidth]{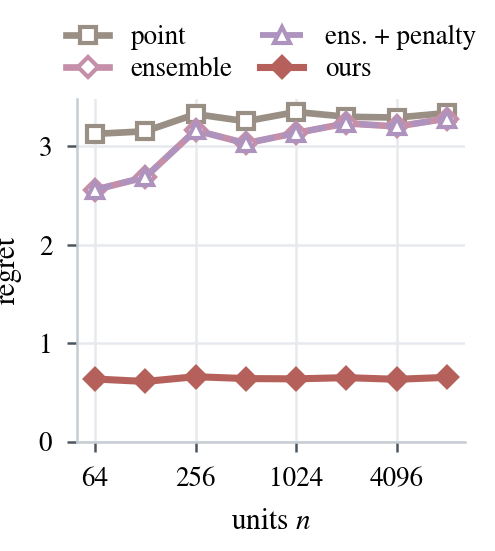}\caption{Regret vs.\ pairwise data.}\end{subfigure}\hfill
\begin{subfigure}[t]{0.2354\textwidth}\centering\includegraphics[width=\linewidth]{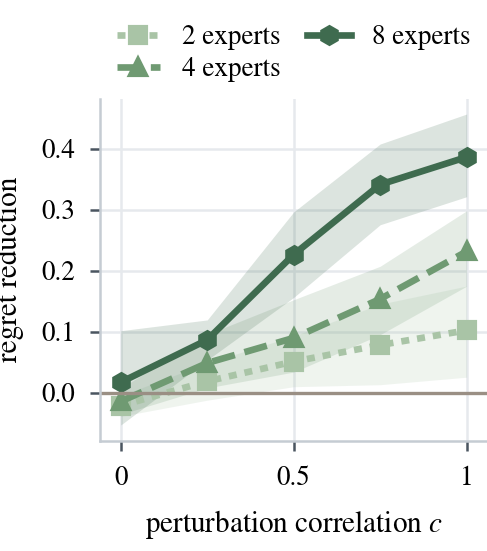}\caption{Joint gain vs.\ correlation.}\label{fig:joint}\end{subfigure}
\caption{Numerical checks of the analysis on simplified models. (a) Theorem~\ref{thm:point} on a one-dimensional threshold model whose residual is an interface error (x-axis, s.d.) plus an irreducible error of s.d.\ $\sigma$. (b, c) Proposition~\ref{prop:disagree} on chains of four experts: residual s.d.\ and ensemble disagreement (b) and regret (c) against the number of pairwise units $n$. (d) Proposition~\ref{prop:ident} on chains of 2 to 8 experts: regret reduction of the joint over the independent distribution against the correlation $c$ of hidden perturbations.}\label{fig:checks}
\end{figure*}
\begin{table}[t]
\caption{Evaluation metrics.}\label{tab:metrics}
\centering\small\setlength{\tabcolsep}{4pt}\renewcommand{\arraystretch}{1.1}
\begin{tabular}{llc}
\toprule
\rowcolor{headrow} Metric & Definition & Best \\
\midrule
Regret & $\frac1N\sum_n\big[R(a^*_n)-R(\hat a_n)\big]$ & $\downarrow$ \\
Over-confidence & $\frac1N\sum_n\big[p(\hat a_n)-\hat p(\hat a_n)\big]$ & $\to0$ \\
Return & $\frac1N\sum_n R(\hat a_n)$ & $\uparrow$ \\
Failure rate & $\frac1N\sum_n p(\hat a_n)$ & $\downarrow$ \\
\bottomrule
\end{tabular}
\end{table}

\paragraph{Error binning.} The residuals are typically heteroscedastic, their size changing with the predicted value. For each edge $e$ we therefore split its residuals into four bins $b$ at the quartiles of $\hat y_e=\hat g_e(s_i)$ and compute, for each bin, the mean $\mu_{e,b}$ and standard deviation $\sigma_{e,b}$ of its residuals. The correlation between the two tests of a unit gives $\rho_e$, the share of edge $e$'s error variance that persists across tests:
\begin{equation}\label{eq:law}
\begin{aligned}
q_e(r\mid\hat y_e)&=\mathcal N\big(\mu_{e,b(\hat y_e)},\sigma^2_{e,b(\hat y_e)}\big),\\
\rho_e&=\max\Big(0,\ \frac{1}{|\mathcal U_e|}\sum_{u\in\mathcal U_e}\tilde r^0_{e,u}\,\tilde r^1_{e,u}\Big),
\end{aligned}
\end{equation}
where $b(\hat y_e)$ is the bin into which $\hat y_e$ falls. Here and below, $\tilde r$ denotes a residual standardised to zero mean and unit variance over the units involved.

\paragraph{Correlation estimation.} The errors of different edges can be correlated. If the pairwise datasets of two edges share units $\mathcal U_{ee'}=\mathcal U_e\cap\mathcal U_{e'}$, the correlation of their persistent errors is estimated from the average product of their standardised residuals:
\begin{equation}\label{eq:corr}
C_{ee'}=\frac{1}{\sqrt{\gamma_e\gamma_{e'}}}\,\frac{1}{|\mathcal U_{ee'}|}\sum_{u\in\mathcal U_{ee'}}\tilde r_{e,u}\,\tilde r_{e',u},
\end{equation}
where $r_{e,u}=\tfrac12\big(r^0_{e,u}+r^1_{e,u}\big)$ is the residual of unit $u$ averaged over its two tests. Averaging dilutes the persistent part of the residual, and dividing by $\sqrt{\gamma_e\gamma_{e'}}$ with $\gamma_e=2\rho_e/(1+\rho_e)$ removes this dilution, so $C$ is the correlation of $\mathbf z^{(m)}$ in Eq.~\eqref{eq:rollout}. The correlations of all pairs of edges form the $|E|\times|E|$ correlation matrix $C$, whose diagonal entries are one. If the pairwise datasets of two edges share units, their entry is estimated by Eq.~\eqref{eq:corr}. Otherwise it is inferred from the other pairs when the conditions of Proposition~\ref{prop:ident} hold, and set to zero if they do not. $C$ is finally projected to the nearest valid correlation matrix. Our method always draws the errors with this $C$, which we call the joint distribution (\textit{joint}). When no pairwise datasets share units, $C=I$ and the joint distribution reduces to independent distributions (\textit{indep.}).

\paragraph{Monte Carlo rollout.} At test time, we run $M$ Monte Carlo rollouts for each candidate plan $a$. Each rollout simulates the whole system in the causal order of $G$ with the same $a$, $x$, experts and interfaces and differs only in the sampled residuals, so each rollout is one possible realisation of the errors. An edge may be queried several times in a rollout, for instance once per time step. The $t$-th query of edge $e$ in rollout $m$ takes the sampled prediction $\tilde s^{(m,t)}_i$ of its upstream expert $F_i$ as input and outputs the prediction plus a sampled residual:
\begin{equation}\label{eq:rollout}
\begin{aligned}
\tilde y^{(m,t)}_e&=\hat g_e(\tilde s^{(m,t)}_i)+\mu_{e,b}+\sigma_{e,b}\,\xi^{(m,t)}_e,\\
\xi^{(m,t)}_e&=\sqrt{\rho_e}\,z^{(m)}_e+\sqrt{1-\rho_e}\,\epsilon^{(m,t)}_e.
\end{aligned}
\end{equation}
$\tilde y^{(m,t)}_e$ replaces the corresponding entry of $F_j$'s prediction, which is passed on to the next edge as $\tilde s_j$. The standard Gaussian $\xi^{(m,t)}_e$ combines two parts. The vector $\mathbf z^{(m)}\sim\mathcal N(\mathbf 0,C)$ follows a multivariate Gaussian distribution. Its component $z^{(m)}_e$ is the persistent error of edge $e$ in rollout $m$. The term $\epsilon^{(m,t)}_e$ follows a standard Gaussian distribution $\mathcal N(0,1)$. The coefficients $\sqrt{\rho_e}$ and $\sqrt{1-\rho_e}$ keep the variance of $\xi$ at one. Finally, each plan is scored by
\begin{equation}\label{eq:plan}
\begin{aligned}
\hat J(a)&=\frac1M\sum_{m=1}^M\Phi\big(\tilde{\mathbf y}^{(m)};a,x\big),\\
\hat p(a)&=\frac1M\sum_{m=1}^M\mathbf 1\big(\tilde{\mathbf y}^{(m)};a,x\big),
\end{aligned}
\end{equation}
where $\hat J(a)$ is the expected return and $\hat p(a)$ the failure probability of plan $a$. All outputs $\tilde y^{(m,t)}_e$ of rollout $m$ form the vector $\tilde{\mathbf y}^{(m)}=[\tilde y^{(m,1)}_1,\tilde y^{(m,2)}_1,\dots,\tilde y^{(m,T_{|E|})}_{|E|}]$, where $T_e$ is the number of queries of edge $e$. The failure indicator $\mathbf 1(\mathbf y;a,x)$ is $1$ if any entry of $\mathbf y$ violates a threshold of $\Phi(\cdot\,;a,x)$ and $0$ otherwise. The chosen plan is $\hat a=\arg\max_a\hat J(a)$.

\begin{table}[t]
\caption{Regret against pairwise experiments $n$ per interface in logistics. $^\dagger$Privileged.}\label{tab:d1budget}
\centering\small\setlength{\tabcolsep}{6pt}
\begin{tabular}{lcccc}
\toprule
\rowcolor{headrow} Method \hfill $n$ & 64 & 256 & 1024 & 4096 \\
\midrule
Point (learned) & 1.073 & 0.958 & 0.942 & 0.958 \\
Point (doc.\ glue) & 0.840 & 0.840 & 0.840 & 0.840 \\
Ensemble & 0.700 & 0.767 & 0.808 & 0.845 \\
Per-expert & \textbf{0.642} & 0.532 & 0.512 & 0.523 \\
Tuned margin$^\dagger$ & 0.698 & 0.526 & 0.501 & 0.482 \\
\rowcolor{oursrow}\textbf{Ours} & 0.685 & \textbf{0.525} & \textbf{0.498} & \textbf{0.479} \\
\bottomrule
\end{tabular}
\end{table}
\begin{figure*}[t]
\centering
\includegraphics[width=0.33\textwidth]{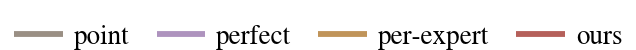}\\[1pt]
\begin{subfigure}[t]{0.240\textwidth}\centering\includegraphics[width=\linewidth]{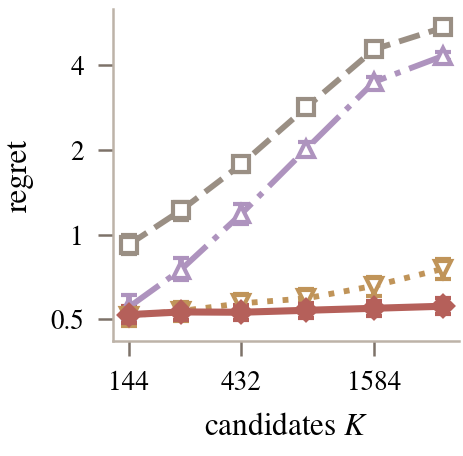}\caption{Logistics.}\end{subfigure}\hfill
\begin{subfigure}[t]{0.242\textwidth}\centering\includegraphics[width=\linewidth]{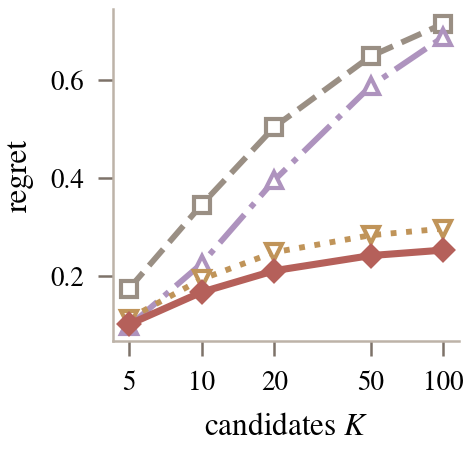}\caption{Wind farm.}\end{subfigure}\hfill
\begin{subfigure}[t]{0.241\textwidth}\centering\includegraphics[width=\linewidth]{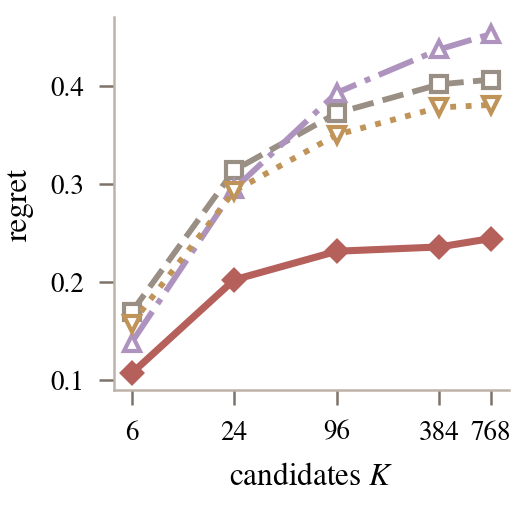}\caption{EV depot, MLP.}\end{subfigure}\hfill
\begin{subfigure}[t]{0.241\textwidth}\centering\includegraphics[width=\linewidth]{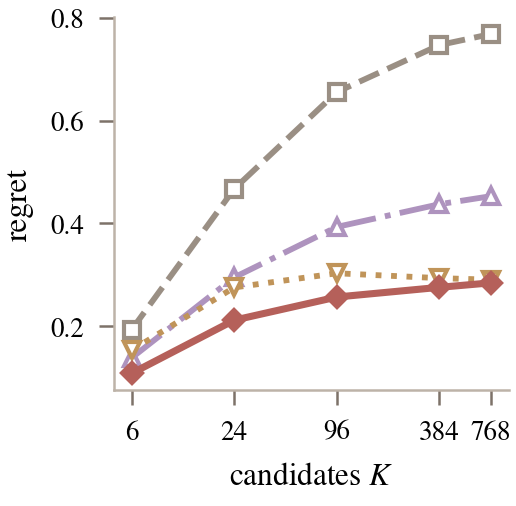}\caption{EV depot, LinDistFlow.}\end{subfigure}
\caption{Regret of the chosen plan against the number of candidate plans $K$. (a) Logistics, 144 to 3120 plans. (b) Kelmarsh wind farm, $K$ candidate power commitments for the downstream turbine. (c, d) EV depot with an MLP or a LinDistFlow grid expert, $K$ plans drawn at random from 768.}\label{fig:density}\label{fig:d3search}
\end{figure*}
\begin{figure}[t]
\centering
\includegraphics[width=\linewidth]{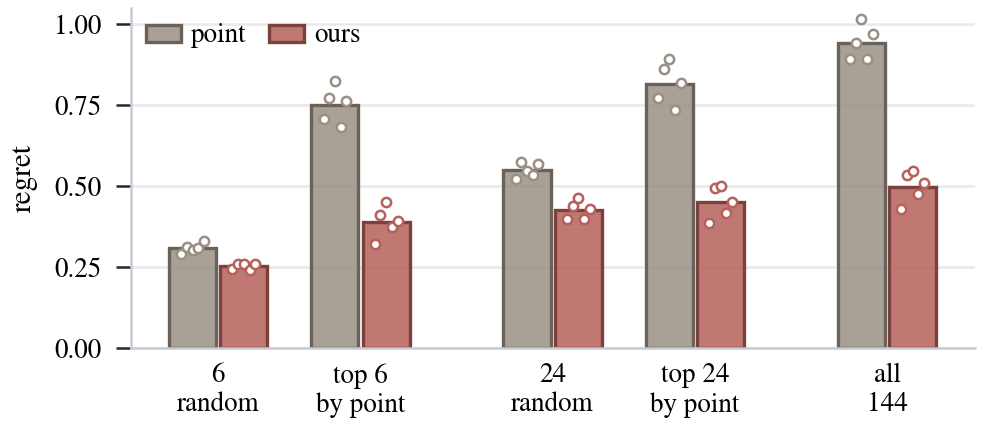}
\caption{Regret in logistics when the candidates are drawn at random or are the plans that point composition rates highest.}\label{fig:candgen}
\end{figure}

\section{Experiments}\label{sec:exp}
\paragraph{Setting.} We use four simulated composites with hidden ground truth and two real systems. The simulated composites are coupled logistics (\ds{Logistics}) with a neural vehicle model, a graph bridge model and a battery program, an EV depot (\ds{EV depot}) whose ground truth is pandapower AC power flow \citep{thurner2018pandapower} and whose grid expert is an MLP (\ds{MLP}) or LinDistFlow (\ds{LDF}), with a further variant on real load (\ds{real load}), a cold-chain drone (\ds{Drone}) with a Gemini rules expert, and synthetic chains of up to eight experts (\ds{8-chain}), one of which contains a pixel world model (\ds{Pixel}). The real systems are a production line (\ds{Production}) \citep{supergus2020msf} and three wind farms (\ds{Wind}). On Kelmarsh \citep{plumley2025kelmarsh} we compose upstream--downstream turbine pairs (\ds{pairs}) and chains of up to four interfaces, and on Penmanshiel \citep{penmanshiel2022data} and Hill of Towie \citep{clerc2026hilloftowie} we place up to eight interfaces in front of every target turbine (\ds{8 links}). All methods share experts, pairwise data and planner. Baselines are point composition with learned, documented or perfect interfaces, ensembles, per-expert residuals and privileged references using joint outcomes (Appendix~\ref{app:domains}). Metrics are averaged over $N$ unseen test tasks (Table~\ref{tab:metrics}), where $a^*_n$ is the best plan of task $n$, $\hat a_n$ the plan the planner chooses, $R(a)$ the true return of plan $a$, and $p(a)=\mathbf 1(\mathbf y;a,x)\in\{0,1\}$ its true failure with $\mathbf y$ the true values under plan $a$.

\subsection{Search turns composition errors into failures}\label{sec:exp-search}
\paragraph{Simplified models.} We check the three results of Section~\ref{sec:theory} on simplified models with known ground truth (Figure~\ref{fig:checks}). First, a better interface does not rescue point composition. As the interface error shrinks to zero, point composition still loses about half the value, whereas composing the calibrated error reaches the floor set by the irreducible error (a), as Theorem~\ref{thm:point} predicts. Second, ensembles cannot see the connection error. As pairwise data grow, their disagreement shrinks while the residual does not (b), so the ensemble's regret rises towards that of point composition, whereas ours stays low (c). The learned experts of logistics follow the same trend (Table~\ref{tab:d1budget}). Third, dependence pays off when it is present. With overlapping pairwise datasets, $C$ is identified (Proposition~\ref{prop:ident}), and the joint distribution gains nothing for uncorrelated perturbations but more as their correlation and the chain length grow (d).

\begin{table}[t]
\caption{Return and failure rate by the plan dimension $d$.}\label{tab:cemmain}
\centering\small\setlength{\tabcolsep}{4.5pt}
\begin{tabular}{llccc>{\columncolor{oursrow}}c}
\toprule
\rowcolor{headrow} $d$ & Metric & Point & Perfect if. & Per-expert & \textbf{Ours} \\
\midrule
\multirow{2}{*}{2} & Return & $-$1.28 & $-$0.80 & 0.27 & \textbf{1.51} \\
 & Failure (\%) & 53 & 44 & 25 & \textbf{2} \\
\cmidrule(lr){1-6}
\multirow{2}{*}{4} & Return & $-$1.33 & $-$0.46 & 0.13 & \textbf{1.60} \\
 & Failure (\%) & 54 & 39 & 28 & \textbf{1} \\
\cmidrule(lr){1-6}
\multirow{2}{*}{8} & Return & $-$1.27 & $-$0.67 & 0.20 & \textbf{1.53} \\
 & Failure (\%) & 54 & 44 & 28 & \textbf{3} \\
\bottomrule
\end{tabular}
\end{table}
\begin{table*}[t]
\caption{Regret and over-confidence of the chosen plan on seven simulated and three real data sets.}\label{tab:main}
\centering\scriptsize\setlength{\tabcolsep}{3pt}
\begin{fittab}
\begin{tabular}{llccccccc|ccc}
\toprule
&& \multicolumn{7}{c|}{Simulated composites} & \multicolumn{3}{c}{Real data} \\
\cmidrule(lr){3-9}\cmidrule(lr){10-12}
\rowcolor{headrow} & &  & \multicolumn{3}{c}{EV depot} &  &  &  &  & \multicolumn{2}{c}{Wind} \\
\cmidrule(lr){4-6}\cmidrule(lr){11-12}
\rowcolor{headrow} & \multirow{-2}{*}{Method} & \multirow{-2}{*}{Logistics} & MLP & LDF & real load & \multirow{-2}{*}{Drone (LLM)} & \multirow{-2}{*}{Pixel} & \multirow{-2}{*}{8-chain} & \multirow{-2}{*}{Production} & pairs & 8 links \\
\midrule
& Point composition & 0.942 & 0.360 & 0.608 & 0.423 & 1.03 & 2.85 & 3.11 & 0.464 & 0.649 & 0.907 \\
 & Per-expert residuals & 0.512 & 0.341 & 0.338 & 0.383 & 0.859 & 1.03 & 1.86 & 0.297 & 0.283 & 0.574 \\
\rowcolor{oursrow} \multirow{-3}{*}{Regret} & Ours & \textbf{0.498} & \textbf{0.235} & \textbf{0.240} & \textbf{0.289} & \textbf{0.847} & \textbf{0.916} & \textbf{0.815} & \textbf{0.282} & \textbf{0.242} & \textbf{0.430} \\
\midrule
& Point composition & +8.6 & +5.4 & +17.2 & +5.9 & +12.7 & +47.7 & +53.1 & +12.9 & +40.1 & +43.6 \\
 & Per-expert residuals & +2.0 & +5.6 & $-$10.0 & +5.7 & +6.4 & $-$2.6 & +27.9 & +2.8 & +10.4 & +24.3 \\
\rowcolor{oursrow} \multirow{-3}{*}{\shortstack[l]{Over-\\conf.}} & Ours & \textbf{+0.5} & \textbf{+0.4} & \textbf{+2.6} & \textbf{+0.3} & \textbf{+6.3} & \textbf{+0.1} & \textbf{+4.1} & \textbf{+2.5} & \textbf{+0.2} & \textbf{+1.6} \\
\bottomrule
\end{tabular}\end{fittab}
\end{table*}
\paragraph{Denser plan sets.} Theorem~\ref{thm:point} predicts that point composition fails through selection, so its regret should grow as candidate plans crowd a threshold. Refining the plan set confirms this in logistics, the EV depot and a real wind farm (Figure~\ref{fig:density}): point composition and even a perfect interface degrade steeply as the search widens, whereas ours stays almost flat and pulls away from per-expert residuals under wide search, when the selected plans' error lives on a connection. The failure is a property of searching over point predictions, not of an inaccurate interface.

\paragraph{The failure comes from selection.} If point composition fails because search selects plans with overestimated margins, its loss should depend on where the candidates come from. In logistics we compare random candidates with the plans that point composition rates highest, the usual proposal step of a planner (Figure~\ref{fig:candgen}). At the same set size, point composition's regret more than doubles on its own proposals, and its gap to ours grows about sixfold, from 0.06 to 0.36 with six candidates. Point predictions mislead exactly where a planner looks.

\paragraph{Continuous search.} Does the failure persist when the plan $a$ is optimised in a continuous space rather than chosen from a finite set $\mathcal A$? We let $a\in[0,1]^d$ have $d=2$ to $8$ continuous components, and every planner maximises $\hat J(a)$ on its own composed model with the same cross-entropy search (Table~\ref{tab:cemmain}). The optimiser exploits point predictions even harder. Point composition fails on about half the tasks and a perfect interface on about 40\%, whereas composing the calibrated errors keeps failures within 3\% for every $d$. The stronger the search, the more calibration matters.

\subsection{Main results}\label{sec:exp-main}
Does CALICO remove the overconfidence of point composition under search? Table~\ref{tab:main} reports the regret of the chosen plan and how much the composer overstates its success. Ours has the lowest regret and the most accurate success predictions in all ten domains. Per-expert residuals come close only where the experts' own error dominates. Table~\ref{tab:strongmain} further compares strong uncertainty-aware baselines from model-based planning, namely a bootstrap ensemble of interfaces (Ensemble) \citep{lakshminarayanan2017ensembles}, optionally with a disagreement or MOPO \citep{yu2020mopo} penalty (+ disagreement, + MOPO), PETS-style probabilistic ensembles (PETS) \citep{chua2018pets} and end-to-end models trained on joint trials (E2E), and ours outperforms them as well. Further baselines are in Appendix Table~\ref{tab:baselines}.
\begin{table}[t]
\caption{Strong baselines in logistics. $^\dagger$Privileged.}\label{tab:strongmain}
\centering\small\setlength{\tabcolsep}{4pt}\renewcommand{\arraystretch}{1.1}
\begin{tabular}{lcc}
\toprule
\rowcolor{headrow} Method & Regret & $\Delta$ vs.\ ours \\
\midrule
Point & 0.942 & $+0.48$ [0.42, 0.52] \\
Ensemble & 0.808 & $+0.34$ [0.30, 0.39] \\
\quad + disagreement$^\dagger$ & 0.802 & $+0.33$ [0.29, 0.38] \\
\quad + MOPO$^\dagger$ & 0.673 & $+0.21$ [0.17, 0.25] \\
PETS & 0.488 & $+0.02$ [0.00, 0.04] \\
E2E, 4k joint$^\dagger$ & 2.880 & $+2.41$ [2.36, 2.47] \\
E2E, 16k joint$^\dagger$ & 0.858 & $+0.39$ [0.36, 0.43] \\
\rowcolor{oursrow}\textbf{Ours} & \textbf{0.468} & --- \\
\bottomrule
\end{tabular}
\end{table}
\begin{figure*}[t]
\centering
\begin{subfigure}[t]{0.2420\textwidth}\centering\includegraphics[width=\linewidth]{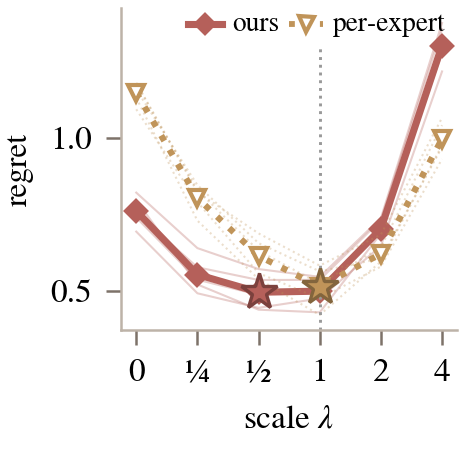}\caption{Logistics.}\end{subfigure}\hfill
\begin{subfigure}[t]{0.2509\textwidth}\centering\includegraphics[width=\linewidth]{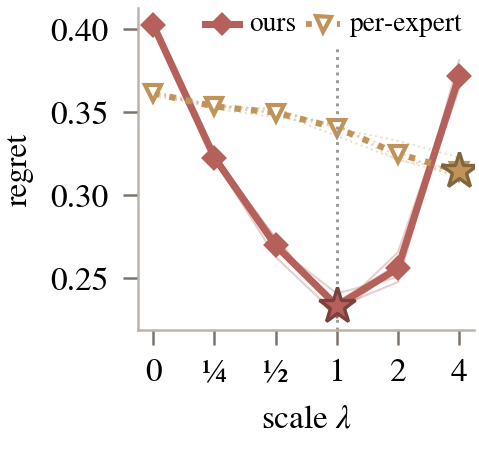}\caption{EV depot.}\end{subfigure}\hfill
\begin{subfigure}[t]{0.2415\textwidth}\centering\includegraphics[width=\linewidth]{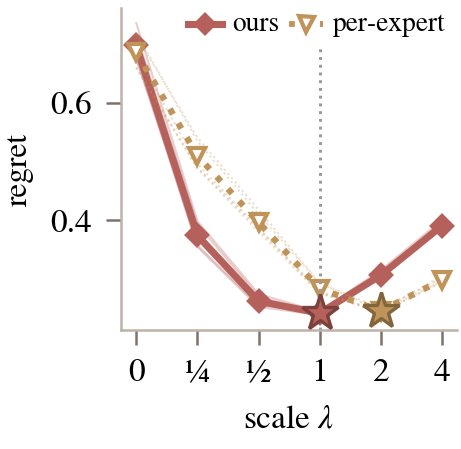}\caption{Wind farm.}\end{subfigure}\hfill
\begin{subfigure}[t]{0.2415\textwidth}\centering\includegraphics[width=\linewidth]{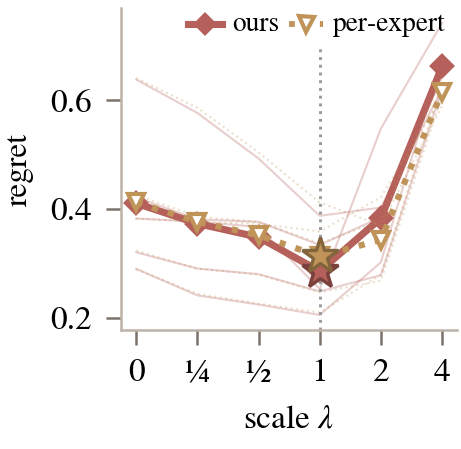}\caption{Production line.}\end{subfigure}
\caption{Scaling the composed errors by $\lambda$ (thin: seeds; stars: minimiser of the mean; dotted: the estimated scale $\lambda{=}1$).}\label{fig:lambda}
\end{figure*}

\subsection{Why calibration matters}\label{sec:exp-checks}
\paragraph{Calibrated error scale.} Does the gain come merely from adding noise? We scale the random term $\sigma_{e,b}\,\xi^{(m,t)}_e$ of Eq.~\eqref{eq:rollout} by $\lambda$ (Figure~\ref{fig:lambda}). The curves are U-shaped, aggressive for small $\lambda$ and conservative for large, minimised near $\lambda=1$. The pairwise data thus give the right scale without tuning on joint data. Per-expert residuals often need $\lambda\ge2$, because the experts' own data miss the connection's variance.

\begin{figure}[!tb]
\centering
\raisebox{-.5\height}{\includegraphics[width=0.250\linewidth]{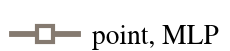}}\hspace{0.04\linewidth}\raisebox{-.5\height}{\includegraphics[width=0.567\linewidth]{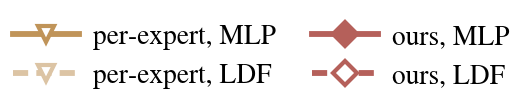}}\\[1pt]
\begin{subfigure}[t]{0.494\linewidth}\centering\includegraphics[width=\linewidth]{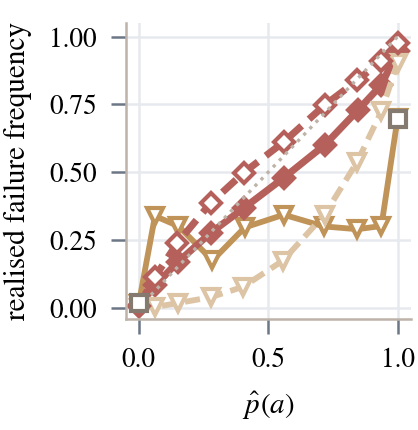}\caption{Reliability.}\end{subfigure}\hfill
\begin{subfigure}[t]{0.449\linewidth}\centering\includegraphics[width=\linewidth]{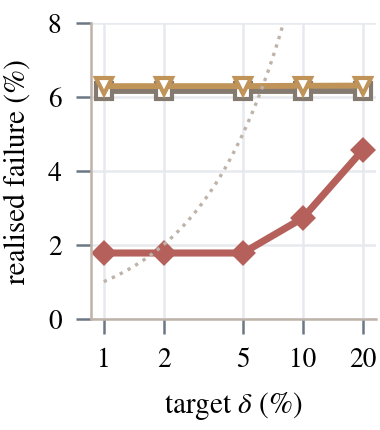}\caption{Risk target.}\end{subfigure}
\caption{Risk control on the EV depot. (a) Predicted against realised failure frequency, with point composition only at $\hat p=0$ and $1$. (b) Realised failure against the target $\delta$.}\label{fig:riskmain}
\end{figure}

\paragraph{Calibrated risk.} Can a planner rely on $\hat p(a)$ to control risk? Our $\hat p(a)$ lies close to the diagonal, whereas per-expert residuals barely track the realised risk and point composition gives only 0 or 1 (Figure~\ref{fig:riskmain}a). Hence, when $\hat J(a)$ is maximised only over plans with $\hat p(a)\le\delta$, only ours keeps the realised failure near or below the target, while the other two fail at the same rate whatever $\delta$ (Figure~\ref{fig:riskmain}b).

\paragraph{LLM planning agents.} Does CALICO help LLM agents plan? We give each agent a rollout tool that composes either point predictions or our calibrated errors, with otherwise identical descriptions (Table~\ref{tab:agentmain}). Calibrated errors lower the regret of every agent, roughly by half for the stronger agents. The benefit therefore comes from the error model rather than from the planner.

\begin{table}[t]
\caption{Regret of LLM planning agents in logistics with a point or calibrated rollout tool.}\label{tab:agentmain}
\centering\small\setlength{\tabcolsep}{4pt}\renewcommand{\arraystretch}{1.1}
\begin{tabular}{lccc}
\toprule
\rowcolor{headrow} Planner & Point tool & Calibrated & Difference \\
\midrule
Tool alone & 0.986 & \textbf{0.438} & $-$0.55\,{\scriptsize$\pm$0.16} \\
Gemini 3.8 Flash & 0.935 & \textbf{0.400} & $-$0.54\,{\scriptsize$\pm$0.17} \\
DeepSeek-V4-Pro & 1.000 & \textbf{0.412} & $-$0.59\,{\scriptsize$\pm$0.18} \\
Qwen2.5-7B & 1.141 & \textbf{0.602} & $-$0.54\,{\scriptsize$\pm$0.18} \\
Hermes-3-8B & 1.615 & \textbf{1.404} & $-$0.21\,{\scriptsize$\pm$0.12} \\
\bottomrule
\end{tabular}
\end{table}
\begin{figure}[t]
\centering
\includegraphics[width=0.326\linewidth]{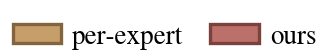}\\[1pt]
\begin{subfigure}[t]{0.493\linewidth}\centering\includegraphics[width=\linewidth]{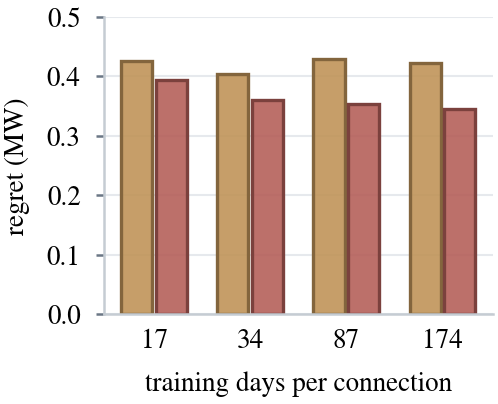}\caption{Regret.}\end{subfigure}\hfill
\begin{subfigure}[t]{0.487\linewidth}\centering\includegraphics[width=\linewidth]{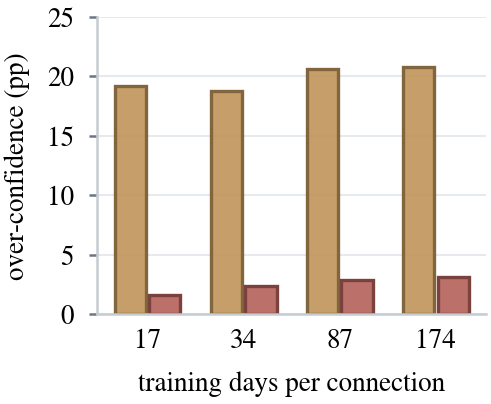}\caption{Over-confidence.}\end{subfigure}
\caption{Pairwise dataset size on the real wind chains.}\label{fig:windrig}
\end{figure}
\begin{figure}[t]
\centering
\begin{subfigure}[t]{0.49\linewidth}\centering\includegraphics[width=\linewidth]{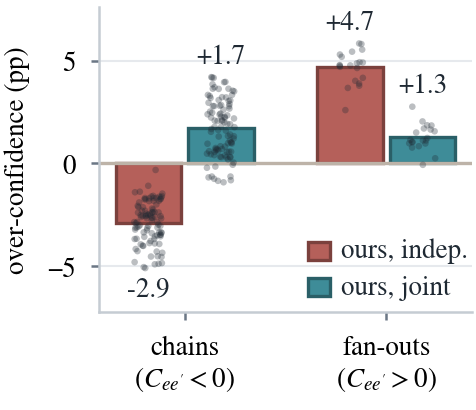}\caption{Over-confidence.}\end{subfigure}\hfill
\begin{subfigure}[t]{0.49\linewidth}\centering\includegraphics[width=\linewidth]{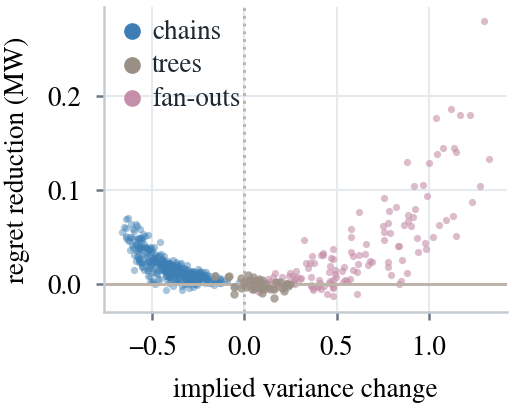}\caption{Regret reduction vs.\ variance change.}\end{subfigure}
\caption{Dependence of either sign on real wind farms. (a) Over-confidence on chains ($C_{ee'}<0$) and fan-outs ($C_{ee'}>0$). (b) Regret of independent minus joint distributions against the implied variance change $\mathbf 1^\top C\mathbf 1/|E|-1$.}\label{fig:dep}
\end{figure}

\subsection{Real wind farms}\label{sec:exp-real}
On the Kelmarsh chains, we increase the training days per connection from 17 to 174 (Figure~\ref{fig:windrig}). The over-confidence of per-expert residuals stays near 20 points, whereas ours stays close to calibrated at every data size and, with only 17 days, beats per-expert residuals with ten times as many. On a real system, over-confidence thus comes from unmodelled connection errors rather than too little data.

\subsection{Dependent connections of either sign}\label{sec:exp-dep}
Pairwise datasets that share test units estimate the correlation matrix $C$ between edges (Eq.~\eqref{eq:corr}), and we test its effect on two structures of real wind farms (chains and fan-outs). Independent distributions err in opposite directions in the two structures, whereas the joint distribution stays close to calibrated in both (Figure~\ref{fig:dep}a). The size of their error is measured by $\mathbf 1^\top C\mathbf 1/|E|-1$, the relative deviation of the variance of a sum of $|E|$ standardised errors from the independent assumption. The regret reduction of the joint distribution grows as this quantity moves away from zero, and chains, fan-outs and trees, where the two signs of dependence roughly cancel, all lie on one V-shaped curve (Figure~\ref{fig:dep}b). Therefore, whether dependence is worth modelling can be anticipated before planning.

\section{Conclusion}\label{sec:conclusion}
Planners that compose the point predictions of separately trained heterogeneous world models become overconfident under search. To address this, we proposed CALICO, which calibrates each connection's error on the pairwise data that train the interfaces and composes these errors through the frozen experts. Experiments on simulated and real systems confirm that it largely removes the overconfidence and keeps predicted risk aligned with realised risk. Because it relies on pairwise experiments, future work could extend it to conditions these experiments do not cover and combine it with a whole-system model as joint data accumulate.

\clearpage
\section*{AI Disclosure Statement}
We used generative AI tools in the research and writing for the following purposes: polishing the language of the paper, debugging experiment code, searching for and organising related work, and checking derivations in the proofs. All AI-assisted outputs were verified by the authors. Code changes were validated by rerunning the experiments, bibliographic information was checked against the original sources, and the proofs were checked independently by the authors. No AI tool is listed as an author.

\section*{Impact Statement}
This work concerns planning with several separately trained world models. Its direct consequence is that such planners report risks closer to those they realise. This matters most where overconfident plans are costly, such as grid operation and production screening. In our real data sets, point composition misses commitments or accepts out-of-specification products far more often than it predicts. Calibration holds for the conditions the pairwise datasets cover, so the method does not remove the need for validation on the target system.

\bibliography{references}
\bibliographystyle{icml2027}

\newpage
\appendix
\onecolumn
\section{Algorithm}\label{app:alg}
Algorithm~\ref{alg} summarises Section~\ref{sec:method}.

\begin{algorithm}[h]
\caption{Pairwise-calibrated distributional composition}\label{alg}
\begin{algorithmic}[1]
\REQUIRE frozen experts $\{F_k\}$, expert graph $G$; pairwise data $\mathcal D_e=\{(u,s^0_{i,u},y^0_{e,u},s^1_{i,u},y^1_{e,u})\}$ per edge; query $(x,\mathcal A,\Phi)$
\STATE \textit{Offline, per edge $e=(i\to j)$:}
\FOR{each edge $e$}
  \STATE fit $I_e$ on $\mathcal D_e$ through frozen $F_j$ \COMMENT{Eq.~\eqref{eq:iface}}
  \STATE four-fold over units: held-out residuals $r^0_{e,u},r^1_{e,u}$ and predicted values $\hat y_{e,u}$ \COMMENT{Eq.~\eqref{eq:resid}}
  \STATE per bin $b$ of $\hat y_e$: $\mu_{e,b},\sigma_{e,b}$; $\rho_e\leftarrow\max\big(0,\frac{1}{|\mathcal U_e|}\sum_u\tilde r^0_{e,u}\tilde r^1_{e,u}\big)$ \COMMENT{Eq.~\eqref{eq:law}}
  \STATE $C_{ee'}$ for every edge $e'$ sharing units with $e$ \COMMENT{Eq.~\eqref{eq:corr}}
\ENDFOR
\STATE complete and project the correlation matrix $C$
\STATE \textit{Online, per query} \COMMENT{Eqs.~\eqref{eq:rollout}--\eqref{eq:plan}}
\FOR{each plan $a\in\mathcal A$ and sample $m=1,\dots,M$ (common random numbers)}
  \STATE draw $\mathbf z^{(m)}\sim\mathcal N(\mathbf 0,C)$ once per rollout
  \STATE traverse $G$ in causal order; at query $t$ of edge $e$: $\tilde y^{(m,t)}_e\leftarrow\hat g_e(\tilde s^{(m,t)}_i)+\mu_{e,b}+\sigma_{e,b}\big(\sqrt{\rho_e}\,z^{(m)}_e+\sqrt{1-\rho_e}\,\epsilon^{(m,t)}_e\big)$ with $\epsilon^{(m,t)}_e\sim\mathcal N(0,1)$, pass $\tilde y^{(m,t)}_e$ on
  \STATE $R_m(a)\leftarrow\Phi(\tilde{\mathbf y}^{(m)};a,x)$
\ENDFOR
\STATE \textbf{return} $\hat a=\arg\max_a\hat J(a)$ with $\hat J(a)=\frac1M\sum_m R_m(a)$, and $\hat p(a)$ for every $a$
\end{algorithmic}
\end{algorithm}

\FloatBarrier
\section{Theory: full statements and proofs}\label{app:proofs}

\paragraph{Notation.} A task is a context $x$ with plans $\mathcal A$, $|\mathcal A|=K$. Edge $e=(i\to j)\in E$ has upstream state $s_e=s_i$ and residual $r_e=y_e-\hat y_e\sim P_e(\cdot\mid s_e)$; $\mathbf y(a;\mathbf r)$ is the rollout of plan $a$ with residuals $\mathbf r$ added on the edges, and $|\Phi|\le B$. With $\hat P$ the estimated error distribution,
\begin{equation*}
J(a)=\E_{P}\Phi(\mathbf y(a;\mathbf r)),\quad
\tilde J(a)=\E_{\hat P}\Phi(\mathbf y(a;\mathbf r)),\quad
\hat J_M(a)=\tfrac1M\textstyle\sum_{m}\Phi(\mathbf y(a;\mathbf r^{(m)})),\ \mathbf r^{(m)}\overset{\text{iid}}{\sim}\hat P,
\end{equation*}
$\hat a=\arg\max_a\hat J_M(a)$ and $\operatorname{Reg}(\hat a)=\max_aJ(a)-J(\hat a)$. The point planner sets $\mathbf r\equiv0$. For $|f|\le B$, $|\E_Pf-\E_Qf|\le2B\|P-Q\|_{\mathrm{TV}}$.

\subsection{Threshold inconsistency}
\begin{theorem}[Full version of Theorem~\ref{thm:point}]\label{thm:point-full}
Let $R(a)=v(a)\mathbf 1\{m(a)+r\ge0\}$ with $v(a)=v_0-\kappa m(a)$, $\kappa\ge0$, and $r$ symmetric with standard deviation $\sigma$ and density at most $f_{\max}$ on $[-\delta,0]$. If every interval of length $\delta$ in $[0,2\sigma+\delta]$ contains some margin $m(a)$, then
\begin{equation*}
J(\hat a_{\mathrm{pt}})\le v_0\big(\tfrac12+\delta f_{\max}\big),\qquad
\max_aJ(a)\ge\big(v_0-\kappa(2\sigma+\delta)\big)\Pr(r\ge-2\sigma).
\end{equation*}
\end{theorem}
\begin{proof}
The point planner maximises $v$ over $\{m\ge0\}$, so $m_{\mathrm{pt}}\in[0,\delta]$; some $a'$ has $m(a')\in[2\sigma,2\sigma+\delta]$. By symmetry,
\begin{align*}
J(\hat a_{\mathrm{pt}})&=v(\hat a_{\mathrm{pt}})\big(\tfrac12+\Pr(-m_{\mathrm{pt}}\le r<0)\big)\le v_0\big(\tfrac12+\delta f_{\max}\big),\\
\max_aJ(a)&\ge v(a')\Pr(r\ge-m(a'))\ge\big(v_0-\kappa(2\sigma+\delta)\big)\Pr(r\ge-2\sigma).\qedhere
\end{align*}
\end{proof}

\subsection{Pairwise sufficiency}
Let $\mathcal L_{\mathrm{joint}}(s_e)$ and $\mathcal L_e(s_e)$ be the distributions of $s_e$ in joint tasks and in the pairwise dataset of $e$, and $\hat p_{e,n}$ the estimate of $p_e$ from $n$ records.
\begin{theorem}[Pairwise sufficiency]\label{thm:pairwise}
Assume (A1) $p(\mathbf r\mid\mathbf s)=\prod_ep_e(r_e\mid s_e)$; (A2) $\mathcal L_{\mathrm{joint}}(s_e)\ll\mathcal L_e(s_e)$ for all $e$; (A3) $\|\hat p_{e,n}(\cdot\mid s)-p_e(\cdot\mid s)\|_{\mathrm{TV}}\xrightarrow{P}0$ for $\mathcal L_e$-a.e.\ $s$. Then $\hat J_M(a)\xrightarrow{P}J(a)$ for all $a$ as $\min_en_e,M\to\infty$, and $\Pr(\hat a=a^\star)\to1$ if $a^\star=\arg\max_aJ(a)$ is unique.
\end{theorem}
\begin{proof}
Order the edges of the rollout topologically. By (A1), $P$ and $\hat P$ are products of the sequential kernels $p_{e_k}$ and $\hat p_{e_k}$, so
\begin{equation*}
|\tilde J(a)-J(a)|\le2B\|\hat P-P\|_{\mathrm{TV}}\le2B\sum_k\E_P\big\|\hat p_{e_k}(\cdot\mid s_{e_k})-p_{e_k}(\cdot\mid s_{e_k})\big\|_{\mathrm{TV}}\xrightarrow{P}0,
\end{equation*}
by (A3), (A2) and dominated convergence. Given $\hat P$, $\hat J_M(a)-\tilde J(a)\xrightarrow{P}0$ by the law of large numbers. With $\Delta=J(a^\star)-\max_{a\ne a^\star}J(a)>0$, $\hat a=a^\star$ whenever $\max_a|\hat J_M(a)-J(a)|<\Delta/2$.
\end{proof}
\begin{remark}
Our default, one Gaussian per quartile bin of the predicted value, satisfies (A3) only approximately, and the persistence term of Algorithm~\ref{alg} lies outside (A1). Factors shared by several edges violate (A1); see Appendix~\ref{app:dep-theory}.
\end{remark}

\subsection{Finite-sample regret}
\begin{lemma}\label{lem:tv}
If $|\hat\mu-\mu|\le\sigma\sqrt{2t/n}$ and $|\hat\sigma^2/\sigma^2-1|\le\eta\le\frac12$, then $\|\mathcal N(\mu,\sigma^2)-\mathcal N(\hat\mu,\hat\sigma^2)\|_{\mathrm{TV}}\le\eta+\sqrt{t/n}$.
\end{lemma}
\begin{proof}
Let $\omega=\sigma^2/\hat\sigma^2\in[\frac23,2]$, so $|\omega-1|\le2\eta$ and $|\mu-\hat\mu|/\hat\sigma\le2\sqrt{t/n}$. Since $\omega-1-\log\omega\le(\omega-1)^2$ for $\omega\ge\frac12$, Pinsker's inequality gives
\begin{equation*}
\|\cdot\|_{\mathrm{TV}}\le\sqrt{\tfrac12\mathrm{KL}}=\sqrt{\tfrac14(\omega-1-\log\omega)+\tfrac{(\mu-\hat\mu)^2}{4\hat\sigma^2}}
\le\tfrac12\Big(|\omega-1|+\tfrac{|\mu-\hat\mu|}{\hat\sigma}\Big)\le\eta+\sqrt{t/n}.\qedhere
\end{equation*}
\end{proof}

\begin{theorem}[Full version of Theorem~\ref{thm:finite}]\label{thm:finite-full}
Let $r_e\sim\mathcal N(\mu_e,\sigma_e^2)$ independently across queries and edges and of $s_e$, let edge $e$ be queried at most $T_e$ times per rollout, and let $\hat\mu_e,\hat\sigma_e^2$ be the sample mean and unbiased variance of $n_e$ task-independent held-out residuals. With $t=\log(8|E|/\delta)$ and $n_e-1\ge24t$, with probability at least $1-\delta$,
\begin{equation*}
\operatorname{Reg}(\hat a)\le4B\sum_eT_e\,\varepsilon(n_e,t)+2B\sqrt{\tfrac{2\log(4K/\delta)}{M}},\qquad
\varepsilon(n,t)=2\sqrt{\tfrac{t}{n-1}}+\tfrac{2t}{n-1}+\sqrt{\tfrac tn}.
\end{equation*}
\end{theorem}
\begin{proof}
By the Gaussian tail bound, the chi-square bound of \citet{laurent2000adaptive} and a union bound over $2|E|$ events, with probability at least $1-\delta/2$, for all $e$,
\begin{equation*}
|\hat\mu_e-\mu_e|\le\sigma_e\sqrt{2t/n_e},\qquad|\hat\sigma_e^2/\sigma_e^2-1|\le\eta_e=2\sqrt{\tfrac{t}{n_e-1}}+\tfrac{2t}{n_e-1}\le\tfrac12.
\end{equation*}
By Hoeffding's inequality and a union bound over $K$ plans, $\sup_a|\hat J_M(a)-\tilde J(a)|\le B\sqrt{2\log(4K/\delta)/M}$ with probability at least $1-\delta/2$. On both events, since a rollout has at most $\sum_eT_e$ independent residuals and total variation is subadditive over products,
\begin{align*}
\operatorname{Reg}(\hat a)&\le2\sup_a|\tilde J(a)-J(a)|+2\sup_a|\hat J_M(a)-\tilde J(a)|\\
&\le4B\textstyle\sum_eT_e\|P_e-\hat P_e\|_{\mathrm{TV}}+2B\sqrt{2\log(4K/\delta)/M}
\le4B\sum_eT_e\,\varepsilon(n_e,t)+2B\sqrt{2\log(4K/\delta)/M},
\end{align*}
where the last step is Lemma~\ref{lem:tv}.
\end{proof}
\begin{remark}
Only the Monte Carlo term depends on $K$, through $\log K$; the estimation term decays as $n_e^{-1/2}$, whereas by Theorem~\ref{thm:point-full} the loss of point composition does not vanish as $n_e\to\infty$. Level binning, persistence and cross-fitting lie outside these assumptions, and the theorem treats the held-out residuals as independent draws of the deployed interface's residual.
\end{remark}

\subsection{Ensemble disagreement}
Let $g_\theta(s)=\psi(s)^\top\theta$ with $\sup_s\|\psi(s)\|\le C_\psi$ be fitted by least squares on $n$ records with residual variance $\sigma^2>0$, let $\hat\theta_b$ be bootstrap refits, $D_n(s)^2=\psi(s)^\top\mathrm{Cov}^*(\hat\theta_b)\psi(s)$ and $\hat\sigma_n^2=\frac1n\sum_i(y_i-\psi(s_i)^\top\hat\theta)^2$.
\begin{proposition}[Full version of Proposition~\ref{prop:disagree}]\label{prop:disagree-full}
$\sup_sD_n(s)=O_P(n^{-1/2})$ and $\hat\sigma_n^2\xrightarrow{P}\sigma^2$. In the setting of Theorem~\ref{thm:point-full}, if $f_{\max}$ also bounds the density of $r$ on $[-2\delta,0]$, accepting $a$ iff $m(a)\ge wD_n(a)$ with fixed $w$ gives $J(\hat a_w)\le v_0\big(\frac12+f_{\max}(\delta+w\sup_sD_n(s))\big)\xrightarrow{P}v_0\big(\frac12+\delta f_{\max}\big)$.
\end{proposition}
\begin{proof}
By \citet{freedman1981bootstrap}, $n\,\mathrm{Cov}^*(\hat\theta_b)\xrightarrow{P}\Sigma$, so $\sup_sD_n(s)^2\le C_\psi^2\|\mathrm{Cov}^*(\hat\theta_b)\|_{\mathrm{op}}=O_P(n^{-1})$, and $\hat\sigma_n^2\xrightarrow{P}\sigma^2$ by the law of large numbers. With probability tending to one, $w\sup_sD_n(s)\le\delta$, so the chosen plan has $m(\hat a_w)\le\delta+w\sup_sD_n(s)\le2\delta$; apply the argument of Theorem~\ref{thm:point-full} with this margin.
\end{proof}

\subsection{Dependent connections}\label{app:dep-theory}
A unit property that drives several edges violates (A1). We model $r_{e,u}=\mu_e+\lambda_ez_u+\epsilon_{e,u}$ with independent $z_u\sim\mathcal N(0,1)$ and $\epsilon_{e,u}\sim\mathcal N(0,d_e)$, so $\mathbf r_u\sim\mathcal N(\mu,\lambda\lambda^\top+\mathrm{diag}(d))$. Let $\mathcal U_e$ be the units of the pairwise dataset of $e$, and let $H=(E,E_H)$ join $e,e'$ iff $\mathcal U_e\cap\mathcal U_{e'}\neq\emptyset$.

\begin{proposition}[Full version of Proposition~\ref{prop:ident}]\label{prop:ident-full}
Let $\lambda>0$ and $H$ be connected. If $H$ has an odd cycle, $(\mu,\lambda,d)$ is identified from the marginals of all $r_e$ and the joint distributions of $(r_e,r_{e'})$, $(e,e')\in E_H$. If $H$ is bipartite with parts $A,B$, $\lambda$ is identified only up to $(\lambda_A,\lambda_B)\mapsto(c\lambda_A,\lambda_B/c)$.
\end{proposition}
\begin{proof}
The data identify $\mu_e$, $v_e=\lambda_e^2+d_e$ and $c_{ee'}=\lambda_e\lambda_{e'}$ on $E_H$. With $\beta=\log\lambda$, the latter read $\mathbf M\beta=\log\mathbf c$ for the unsigned incidence matrix $\mathbf M$ of $H$, whose rank is $|E|$ if $H$ has an odd cycle and $|E|-1$ with $\ker\mathbf M=\operatorname{span}(\mathbf 1_A-\mathbf 1_B)$ if $H$ is bipartite. Then $d_e=v_e-\lambda_e^2$.
\end{proof}

\begin{proposition}[Disjoint pairwise datasets cannot reveal dependence]\label{prop:imposs}
If the $\mathcal U_e$ are pairwise disjoint, the pairwise data depend on $P$ only through $(P_e)_e$, and there exist two joint distributions with equal marginals and a two-plan task on which every planner has expected regret bounded away from zero under one of them.
\end{proposition}
\begin{proof}
Disjoint units make the data distribution $\bigotimes_eQ_e(P_e)$. Take $r_1,r_2\sim\mathcal N(0,\sigma^2)$ with correlation $\rho\in\{0,1\}$, plans that succeed iff $r_1+r_2\le m_i$ with $0<m_1<m_2$, and $\varsigma_\rho=\sigma\sqrt{2(1+\rho)}$. Then
\begin{equation}\label{eq:app-two}
J_\rho(a_i)=v_i\Phi_{\mathcal N}(m_i/\varsigma_\rho),\qquad
J_\rho(a_2)>J_\rho(a_1)\iff\tfrac{v_1}{v_2}<\varrho(\varsigma_\rho)=\tfrac{\Phi_{\mathcal N}(m_2/\varsigma_\rho)}{\Phi_{\mathcal N}(m_1/\varsigma_\rho)},
\end{equation}
with $\Phi_{\mathcal N}$ the standard Gaussian distribution function. As $m_1\downarrow0$, $\varrho(\varsigma)\to2\Phi_{\mathcal N}(m_2/\varsigma)$, strictly decreasing in $\varsigma$, so some $m_1$ gives $\varrho(\varsigma_0)>\varrho(\varsigma_1)$, and $v_1/v_2\in(\varrho(\varsigma_1),\varrho(\varsigma_0))$ makes plan 2 optimal for $\rho=0$ and plan 1 for $\rho=1$, with gaps $\Delta_0,\Delta_1>0$. A planner choosing plan 2 with probability $q$ under both has regret $\max\{(1-q)\Delta_0,q\Delta_1\}\ge\Delta_0\Delta_1/(\Delta_0+\Delta_1)$.
\end{proof}

\begin{proposition}[When the marginals suffice]\label{prop:sep}
If $\Phi=\psi+\sum_e\phi_e(r_e)$ with $\psi$ free of residuals, $J$ depends on $P$ only through $(P_e)_e$, since $\E\Phi=\psi+\sum_e\E_{P_e}\phi_e(r_e)$.
\end{proposition}
\begin{remark}
Dependence matters when correlated errors add up before a common threshold, as in \eqref{eq:app-two}, and not when the return separates over edges. Our pairwise datasets share units along a cycle with a chord that closes a triangle, so $H$ has an odd cycle, and the residuals of a rollout are drawn jointly from the fitted one-factor model.
\end{remark}

\FloatBarrier
\section{Implementation details}\label{app:impl}
\paragraph{Experts.} Domain 1: vehicle model, an encoder–head MLP (3$\times$256, SiLU, 24-d latent) trained on 200k local samples; bridge model, a 9-node chain message-passing network (3 rounds, width 128) trained on 150k load tests; battery program with three plus three constants fitted by least squares. Domain 2: flight MLP trained on 100k logs; thermal program fitted on cold-box tests. Domain 3: grid MLP (3$\times$128) trained on 16k power flows of the planning model; charger and thermal programs fitted by least squares.
\paragraph{Interfaces.} Positive maps in log space (2$\times$64 MLP) trained by full-batch Adam through the frozen downstream expert; four-fold cross-validation for residuals.
\paragraph{Composition.} Domain 1: 10 trip segments with the bridge in segment 5; $M{=}16$ Monte Carlo worlds per context; common random numbers across plans. Domain 2: $M{=}64$, with empirical residual buckets per predicted rules category. Domain 3: 8 hours, 3 fixed-point iterations per hour, $M{=}16$.
\paragraph{LLM usage.} Qwen2.5-7B-Instruct and Hermes-3-Llama-3.1-8B run locally with greedy decoding. Gemini 3.8 Flash and DeepSeek-V4-Pro are queried through their official APIs. All queries are cached by prompt, so every LLM number can be recomputed offline, and code, configurations and cached responses will be released with the paper.

\FloatBarrier
\section{Domains, baselines and evaluation protocol}\label{app:domains}\label{sec:setup}
This appendix describes the three simulated domains, the baselines and the evaluation protocol. The settings of the synthetic chains, the pixel world model and the two real systems (production line and wind farms) are given in their own experimental sections.

\paragraph{Domain 1: coupled logistics.} A truck carries up to four items, may reinforce a bridge or take a detour, and chooses a speed (144 plans). The hidden simulator couples three mechanisms: cargo mass $\to$ dynamic axle loads $\to$ bridge collapse; mass and speed $\to$ electric power $\to$ battery state of charge; and battery-management derating $\to$ speed, which feeds back into time, power and the dynamic load on the bridge. The experts are independently trained: a neural latent vehicle model whose outputs are sensor readings (suspension compression in mm, current on a 400\,V reference bus); a message-passing bridge model whose port is axle loads in kN; and a battery program fitted with a deliberately wrong functional form. Their local errors are 1--2\% (battery 2--5\%). Undocumented sensor calibration and $\pm12\%$ per-unit spring variation make the interfaces non-trivial; the latter is unidentifiable from the interface inputs. The pairwise datasets are a test bridge on external power, a dynamometer, and fixed-SoC drives. Test tasks are unseen three-mechanism tasks, with 64--4096 pairwise experiments per interface and 1024 in the main experiments. Particle methods use 80 rollouts, and LLM planning agents are evaluated on 200 test tasks per seed.

\paragraph{Domain 2: cold-chain drone delivery with an LLM expert.} A drone chooses ice packs, airspeed, route and departure slot (72 plans). A neural flight model and a fitted thermal program are composed with a \emph{Gemini} rules expert that reads natural-language airspace notices (UTC/local times, medical exemptions, detours) and predicts the hover hold or a prohibition for a corridor pass. The pass times depend on the flight model's predicted groundspeed. The rules edge carries real LLM errors. We use gemini-3.5-flash-lite (pairwise accuracy 82--87\%, 5 seeds $\times$ 600 test tasks) and gemini-3.5-flash (accuracy 99.5\%, 1 seed $\times$ 300 test tasks).

\paragraph{Domain 3: EV depot on a benchmark feeder.} Four EVs charge overnight at a depot at the end of the residential feeder of the CIGRE LV benchmark network \citep{strunz2014cigre}. Ground truth is pandapower AC power flow \citep{thurner2018pandapower} plus an IEEE C57.91-style transformer hot-spot model \citep{ieee2011c5791}, and the charger derates below 0.94\,pu so that voltage and delivered power form a fixed point within each hour. The experts are an MLP surrogate of the feeder, a fitted charger program and a fitted thermal program. As an alternative grid expert, a LinDistFlow program computes voltages from the planning model's line data alone and never sees a power-flow sample. The grid surrogate is trained on 16k power flows of the utility's \emph{planning model}, whose line impedances are off by up to $\pm15\%$ per line and whose reactive loads are 10\% high; it is therefore not trained on the simulator that provides ground truth. The planner sees only a load forecast; the actual background load deviates from it per day and per hour. Thresholds are voltage $\ge0.90$\,pu, hot-spot $\le110^\circ$C and departure state of charge (72 plans). Pairwise datasets are a real depot run at set power on two hours of one day (grid$\to$charger) and a load bank (grid$\to$thermal); each has 4096 units. On the two further feeders, Kerber village and Dickert long cable, the depot bus is chosen so that 88\,kW of charging lowers its voltage by the same 0.059\,pu as at the CIGRE depot, and the voltage limit lies the same 0.024\,pu below the depot's voltage without charging.

\paragraph{Baselines.} All methods share the experts, the pairwise data and the planner, and tables use the short name in parentheses. \textbf{Point composition} (\textbf{Point}) composes the experts through learned interfaces and plans with their point predictions, ignoring every error. \textbf{Perfect interface} (\textbf{Perfect}) is point composition through an interface that sees the hidden per-unit information, so only the experts' own errors remain. \textbf{Documentation glue} (\textbf{Doc.\ glue}) is point composition through interfaces that an LLM writes from the experts' documentation instead of learning them from pairwise data. \textbf{Bootstrap ensemble} (\textbf{Ensemble}) trains several interfaces on resamples of the pairwise data and plans with their predictions. \textbf{Probabilistic ensemble} (\textbf{PETS}) lets every ensemble member also learn its output noise and plans with sampled trajectories, whose number is given in parentheses \citep{chua2018pets}. \textbf{Per-expert residuals} (\textbf{Per-expert}) calibrate an error distribution on each expert's own training data and therefore miss the error on the connections. \textbf{LLM confidence} uses the LLM expert's own verbalised confidence in each answer in place of a calibrated error distribution. \textbf{Split-conformal margin} (\textbf{Conformal margin}) adds a deterministic safety margin set to a quantile of the same held-out residuals that our method uses \citep{lei2018distribution}. \textbf{Tuned margin} (\textbf{Tuned margin}) adds a deterministic margin whose size is tuned on the outcomes of joint tasks, which no other method observes. \textbf{Ours without persistence} (\textbf{Ours w/o persistence}) draws the residual of a connection independently at every query instead of letting it persist across the queries of one rollout. Two baselines are \emph{privileged}, because they use information that no other method has at planning time, namely the hidden per-unit information (Perfect interface) or the outcomes of joint tasks (Tuned margin). They serve as references rather than competitors, and tables mark them, together with other settings favourable to a baseline, with $^\dagger$.
\paragraph{Evaluation protocol.} Regret is heavy-tailed (a single collapse costs 5--10), so we use 5 expert seeds $\times$ at least 2000 test tasks, or 5 random data splits on real data, and fewer test tasks only where evaluation is expensive (dense plan grids and LLM experts or planners). Intervals are 95\% paired bootstrap intervals over test tasks within each seed. In tables, differences are given as mean $\pm$ half-width of this interval and are grey when it contains zero.

\paragraph{Data.} The simulated domains (logistics, drone, chains, fan-outs, pixel scene) are generated from fixed seeds. The EV depot uses the public CIGRE LV, Kerber village and Dickert feeders in pandapower \citep{strunz2014cigre,thurner2018pandapower}. The five real data sets are public, namely the multi-stage continuous-flow production line \citep{supergus2020msf}, the Kelmarsh and Penmanshiel 2019--2020 and Hill of Towie 2019 SCADA records (CC-BY-4.0) \citep{plumley2025kelmarsh,penmanshiel2022data,clerc2026hilloftowie} and the UCI electricity load diagrams behind the depot's real load \citep{trindade2015electricity}.

\FloatBarrier
\section{Search turns composition errors into failures}\label{sec:density}\label{app:results}

\begin{figure}[!htbp]
\centering\includegraphics[width=0.337\linewidth]{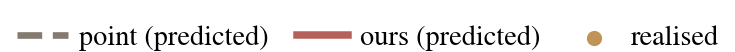}\\[2pt]
\begin{subfigure}[t]{0.184\linewidth}\centering\includegraphics[width=\linewidth]{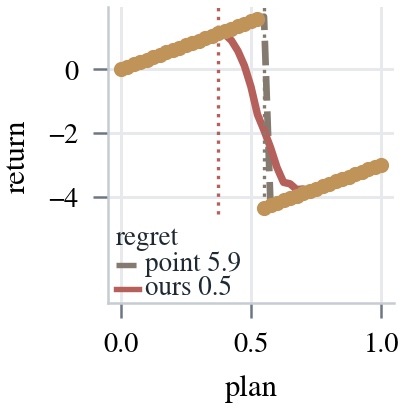}\caption{50th percentile}\end{subfigure}\hspace{0.6em}
\begin{subfigure}[t]{0.184\linewidth}\centering\includegraphics[width=\linewidth]{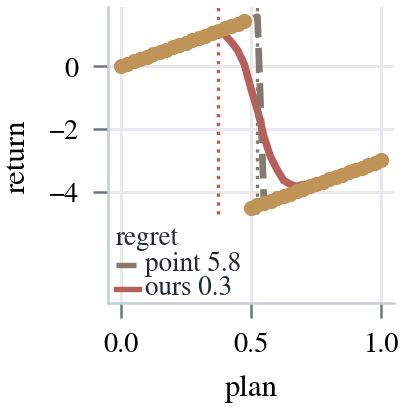}\caption{60th percentile}\end{subfigure}\hspace{0.6em}
\begin{subfigure}[t]{0.184\linewidth}\centering\includegraphics[width=\linewidth]{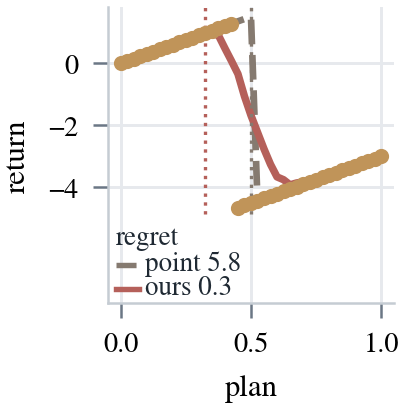}\caption{70th percentile}\end{subfigure}\hspace{0.6em}
\begin{subfigure}[t]{0.184\linewidth}\centering\includegraphics[width=\linewidth]{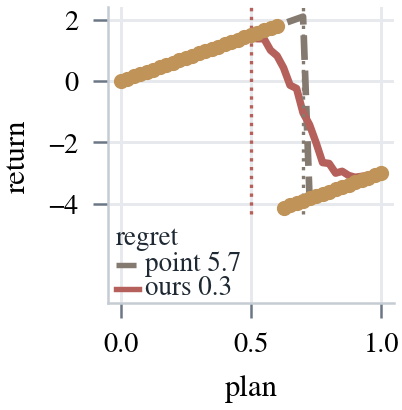}\caption{80th percentile}\end{subfigure}\hspace{0.6em}
\begin{subfigure}[t]{0.184\linewidth}\centering\includegraphics[width=\linewidth]{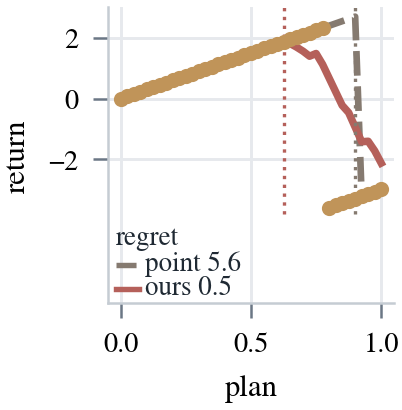}\caption{90th percentile}\end{subfigure}\\[3pt]
\begin{subfigure}[t]{0.182\linewidth}\centering\includegraphics[width=\linewidth]{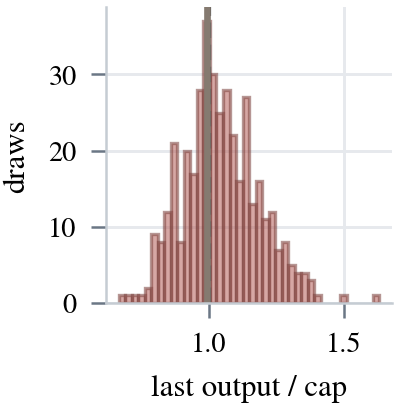}\caption{P(exceed cap) = 0.59}\end{subfigure}\hspace{0.6em}
\begin{subfigure}[t]{0.182\linewidth}\centering\includegraphics[width=\linewidth]{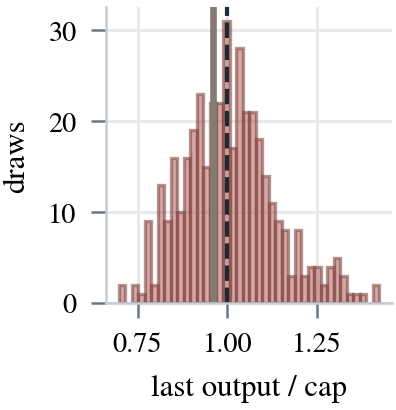}\caption{P(exceed cap) = 0.49}\end{subfigure}\hspace{0.6em}
\begin{subfigure}[t]{0.182\linewidth}\centering\includegraphics[width=\linewidth]{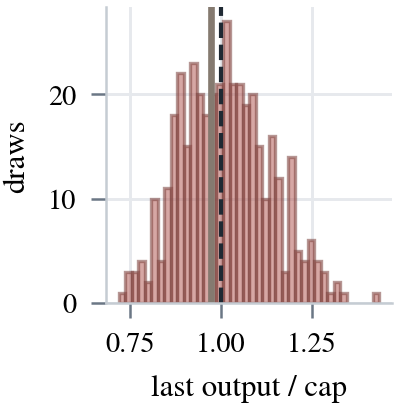}\caption{P(exceed cap) = 0.53}\end{subfigure}\hspace{0.6em}
\begin{subfigure}[t]{0.182\linewidth}\centering\includegraphics[width=\linewidth]{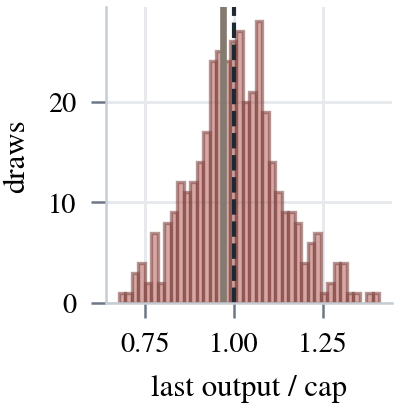}\caption{P(exceed cap) = 0.52}\end{subfigure}\hspace{0.6em}
\begin{subfigure}[t]{0.182\linewidth}\centering\includegraphics[width=\linewidth]{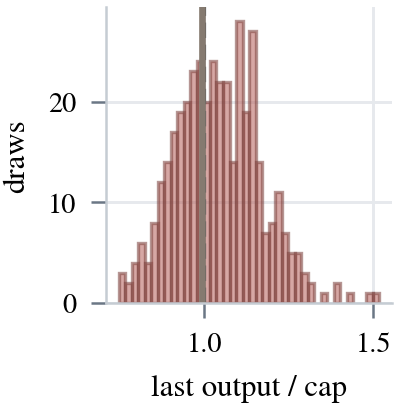}\caption{P(exceed cap) = 0.61}\end{subfigure}

\caption{Five single decisions (chain of $L{=}4$, tasks picked by the percentile of the point composer's overshoot). Top: predicted return of every plan under point composition and under composed calibrated errors, and the realised return (key at lower left: regret of point composition and of ours); dotted lines mark the plans each composer chooses. Bottom: distribution of the composed last output, relative to the cap, at the plan chosen by the point composer; the solid line is the point composer's own prediction and the dashed line the cap.}\label{fig:mechanism}
\end{figure}

\paragraph{Single decisions.} Figure~\ref{fig:mechanism} opens up five tasks of a four-expert chain, chosen by rule at fixed percentiles of how far the point composer overshoots the best feasible plan. In each, the point composer picks a plan its model calls feasible but that lies just past the true limit, and pays almost the full penalty. At that plan the composed distribution straddles the cap, with a failure probability near one half, so the calibrated composer backs off from the threshold.

\begin{figure}[!htbp]
\centering
\begin{subfigure}[t]{0.283\linewidth}\centering\includegraphics[width=\linewidth]{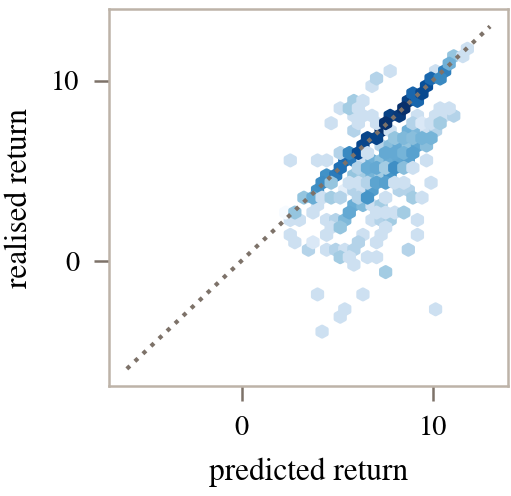}\caption{Point composition}\end{subfigure}\hspace{0.6em}
\begin{subfigure}[t]{0.315\linewidth}\centering\includegraphics[width=\linewidth]{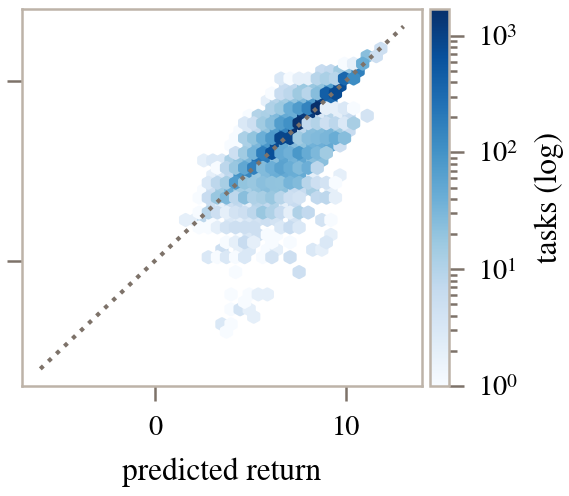}\caption{Ours, binned distribution}\end{subfigure}

\caption{Predicted against realised return of the chosen plan on the EV depot with the MLP grid expert.}\label{fig:anatomy}
\end{figure}

\paragraph{Selection, seen directly.} On the EV depot with pandapower ground truth, plotting the predicted against the realised return of each chosen plan among 768 candidates (Figure~\ref{fig:anatomy}) shows point composition on the diagonal for most tasks but with a heavy tail of plans whose margins were overestimated, which is exactly why they were chosen. A perfect model of every mechanism used as a point predictor is even more optimistic (mean optimism $+0.47$ against $+0.36$ at $K{=}768$), because a more accurate point model is also more confidently wrong at the margin it optimises, whereas composing the calibrated errors keeps its predictions close to the diagonal.

\FloatBarrier
\section{Composing connection errors removes the failure}\label{app:main}
Some baselines need information that only some data sets provide, such as hidden per-unit information, interface documentation or joint outcomes, so they cannot enter Table~\ref{tab:main}. Table~\ref{tab:baselines} compares each with ours where it applies. Ours is better in every row except the tuned margin in logistics, which ties. Even the perfect interface falls behind, because it still passes on the residual that search exploits. The subsections below report each domain in detail.

\begin{table}[t]
\caption{Regret of each baseline on the data sets where it applies. Change: change in regret of ours relative to the baseline. $^\dagger$Privileged.}\label{tab:baselines}
\centering\scriptsize\setlength{\tabcolsep}{4pt}
\begin{tabular}{llccr}
\toprule
\rowcolor{headrow} Baseline & Data set & Baseline & Ours & Change \\
\midrule
\multirow{5}{*}{Perfect interface$^\dagger$} & Logistics & 0.612 & \textbf{0.498} & \cellcolor[RGB]{224,234,245}$-$19\% \\
 & 8-chain & 2.58 & \textbf{0.815} & \cellcolor[RGB]{141,178,218}$-$68\% \\
 & Production & 0.450 & \textbf{0.282} & \cellcolor[RGB]{193,213,235}$-$37\% \\
 & Wind (pairs) & 0.588 & \textbf{0.242} & \cellcolor[RGB]{156,188,224}$-$59\% \\
 & Wind (8 links) & 0.781 & \textbf{0.430} & \cellcolor[RGB]{180,204,231}$-$45\% \\
\midrule
\multirow{1}{*}{Doc.\ glue} & Logistics & 0.840 & \textbf{0.498} & \cellcolor[RGB]{187,209,233}$-$41\% \\
\midrule
\multirow{1}{*}{LLM confidence} & Drone (LLM) & 0.989 & \textbf{0.847} & \cellcolor[RGB]{231,239,247}$-$14\% \\
\midrule
\multirow{2}{*}{Ensemble} & Logistics & 0.808 & \textbf{0.498} & \cellcolor[RGB]{191,212,234}$-$38\% \\
 & Pixel & 2.25 & \textbf{0.916} & \cellcolor[RGB]{156,188,223}$-$59\% \\
\midrule
\multirow{1}{*}{Conformal margin} & EV depot (LDF) & 0.379 & \textbf{0.240} & \cellcolor[RGB]{194,214,235}$-$37\% \\
\midrule
\multirow{3}{*}{Tuned margin$^\dagger$} & Logistics & 0.501 & \textbf{0.498} & \cellcolor[RGB]{254,254,255}$-$1\% \\
 & EV depot (MLP) & 0.351 & \textbf{0.235} & \cellcolor[RGB]{199,217,237}$-$33\% \\
 & EV depot (LDF) & 0.352 & \textbf{0.240} & \cellcolor[RGB]{202,219,238}$-$32\% \\
\bottomrule
\end{tabular}
\end{table}

\subsection{Coupled logistics}\label{sec:d1}

\begin{table}[t]
\centering\small
\caption{Regret on test tasks in coupled logistics.}\label{tab:d1main}
\begin{fittab}\begin{tabular}{lcl}
\toprule
\rowcolor{headrow}Method & Regret $\downarrow$ & $\Delta$ vs.\ ours \\
\midrule
Point & 0.942 & $+0.444${\scriptsize$\pm$0.04} \\
Port-supervised (priv.) & 0.819 & $+0.321${\scriptsize$\pm$0.04} \\
Perfect & 0.612 & $+0.114${\scriptsize$\pm$0.04} \\
Doc.\ glue + ours & 0.695 & $+0.197${\scriptsize$\pm$0.03} \\
Margin, $z{=}1$ & 0.645 & $+0.147${\scriptsize$\pm$0.03} \\
Margin, $z{=}2$ & 1.361 & $+0.863${\scriptsize$\pm$0.04} \\
\rowcolor{oursrow}Ours w/o persistence & 0.505 & \textcolor{gray}{$+0.007${\scriptsize$\pm$0.03}} \\
\rowcolor{oursrow}\textbf{Ours} & \textbf{0.498} & --- \\
\bottomrule
\end{tabular}\end{fittab}
\end{table}

To locate the source of the gain, Table~\ref{tab:d1main} compares variants in logistics that each change one component. Port-supervised interfaces (Port-supervised) are trained with privileged port labels, and they and the perfect interface (Perfect) are more accurate than our learned interfaces but still compose point predictions. Deterministic margins (Margin, $z$) sample no errors and instead subtract $z$ residual standard deviations from every prediction. Documentation glue with calibrated errors (Doc.\ glue + ours) applies our error distributions to interfaces written from documentation. Ours without persistence (Ours w/o persistence) draws the residuals of a unit in its two tests independently. More accurate interfaces, deterministic margins and documentation glue with calibrated errors are all clearly worse than ours, whereas removing persistence barely matters. The gain thus comes from the expectation over calibrated errors on the learned interfaces, not from more accurate interfaces or from caution alone.

\paragraph{Risks are calibrated where decisions are made.} Table~\ref{tab:main} checks only the overall success rate of the chosen plan. To test whether calibration also holds for a single mechanism and over all plans, Table~\ref{tab:calib} takes bridge collapse and compares the predicted and realised collapse probability of the chosen plan, together with the expected calibration error (ECE). For the ECE, every candidate plan of every test task has a predicted and a true collapse probability. These task--plan pairs are sorted into 10 equal-width bins by predicted probability, the deviation of a bin is the absolute difference between its mean predicted and mean true probability, and the ECE is the average of these deviations weighted by the share of pairs in each bin. A larger ECE means that the predicted probabilities deviate further from the true ones overall. Point composition and per-expert residuals both underestimate the collapse risk of the chosen plan, whereas ours predicts it almost exactly and has the lowest ECE. Per-expert residuals fit only each expert's own error and cannot see the per-unit variation on the connection. Only calibrated connection errors thus make the predicted risk trustworthy for a single mechanism and over all plans.

\begin{table}[t]
\centering\small
\caption{Predicted and realised collapse probability of the chosen plan, and ECE over all plans, in logistics.}\label{tab:calib}
\begin{tabular}{lccc}
\toprule
\rowcolor{headrow} & \multicolumn{2}{c}{Collapse of chosen plan (\%)} & \\ \cmidrule(lr){2-3}
\rowcolor{headrow} \multirow{-2}{*}{Method} & Predicted & Realised & \multirow{-2}{*}{ECE (\%) $\downarrow$} \\
\midrule
Point & 2.1 & 3.7 & 2.2 \\
Per-expert residuals & 2.3 & 3.6 & 2.0 \\
\rowcolor{oursrow} Ours & \textbf{3.2} & \textbf{2.9} & \textbf{0.8} \\
\bottomrule
\end{tabular}
\end{table}

\subsection{EV depot with two grid experts}\label{sec:d3}\label{sec:anatomy}

On the pandapower feeder (Table~\ref{tab:d3experts}), we test whether calibration must sit on the connection rather than on the experts. The MLP surrogate is accurate on its own data, but at planning time it sees only a load forecast, so the error that matters lives on the connection. Per-expert calibration therefore barely helps it, and neither does a single margin tuned on joint-task data. Composing the pairwise-calibrated errors is significantly better than every other baseline and recovers 68\% of the gap between point composition and an oracle that sees the true load. The table also uses the LinDistFlow expert to rule out shared lineage between the grid expert and the truth. It fails badly under point composition, and revealing the hidden load does not rescue it, because its error comes from the model itself rather than from missing information. Composing its calibrated errors brings it to the level of the MLP surrogate, so the calibrated connection, not the expert's accuracy, determines decision quality. Split-conformal margins built from the same held-out residuals are significantly worse for both experts, because they make the planner uniformly cautious.

\begin{table}[t]
\centering\small
\caption{Regret on the EV depot with the MLP and the LinDistFlow grid expert.}\label{tab:d3experts}
\begin{fittab}\begin{tabular}{lcccc}
\toprule
\rowcolor{headrow} & \multicolumn{2}{c}{MLP grid expert} & \multicolumn{2}{c}{LinDistFlow grid expert} \\ \cmidrule(lr){2-3}\cmidrule(lr){4-5} \rowcolor{headrow} Method & Regret & $\Delta$ vs.\ ours & Regret & $\Delta$ vs.\ ours \\
\midrule
Point & 0.360 & $+0.125${\scriptsize$\pm$0.02} & 0.608 & $+0.368${\scriptsize$\pm$0.02} \\
Point, hidden load revealed & 0.177 & $-0.058${\scriptsize$\pm$0.01} & 0.554 & $+0.314${\scriptsize$\pm$0.02} \\
Per-expert & 0.341 & $+0.105${\scriptsize$\pm$0.01} & 0.338 & $+0.097${\scriptsize$\pm$0.01} \\
Split-conformal margin, $\alpha{=}0.1$ & 0.353 & $+0.117${\scriptsize$\pm$0.01} & 0.379 & $+0.139${\scriptsize$\pm$0.01} \\
Split-conformal margin, $\alpha{=}0.05$ & 0.356 & $+0.121${\scriptsize$\pm$0.01} & 0.347 & $+0.107${\scriptsize$\pm$0.01} \\
Tuned margin (priv.) & 0.351 & $+0.116${\scriptsize$\pm$0.01} & 0.352 & $+0.112${\scriptsize$\pm$0.01} \\
\midrule Ours w/o persistence & 0.255 & $+0.020${\scriptsize$\pm$0.01} & 0.323 & $+0.082${\scriptsize$\pm$0.01} \\
\rowcolor{oursrow}\textbf{Ours} & \textbf{0.235} & --- & \textbf{0.240} & --- \\
\bottomrule
\end{tabular}\end{fittab}
\end{table}

\paragraph{Further feeders.} The result does not hinge on the feeder. On two further benchmark low-voltage feeders with 4096 pairwise runs per connection (Table~\ref{tab:evfeeders}), composing the calibrated errors lowers regret by 33\% and 22\% relative to point composition and beats per-expert residuals and the tuned margin in every seed.

\begin{table}[!htbp]
\centering\small
\caption{Regret of the EV depot on two further low-voltage feeders. $^\dagger$Privileged.}\label{tab:evfeeders}
\begin{tabular}{lccccc}
\toprule
\rowcolor{headrow} & & & Tuned & Point, hidden & \\
\rowcolor{headrow} \multirow{-2}{*}{Feeder} & \multirow{-2}{*}{Point} & \multirow{-2}{*}{Per-expert} & margin$^\dagger$ & load revealed$^\dagger$ & \multirow{-2}{*}{\textbf{Ours}} \\
\midrule
Kerber village & 0.475 & 0.457 & 0.390 & 0.127 & \textbf{0.319} \\
Dickert long cable & 0.331 & 0.321 & 0.334 & 0.185 & \textbf{0.257} \\
\bottomrule
\end{tabular}
\end{table}

\subsection{Depth and a pixel world model}\label{sec:depth}

\begin{figure}[!htbp]
\centering\begin{subfigure}[t]{0.240\linewidth}\centering\includegraphics[width=\linewidth]{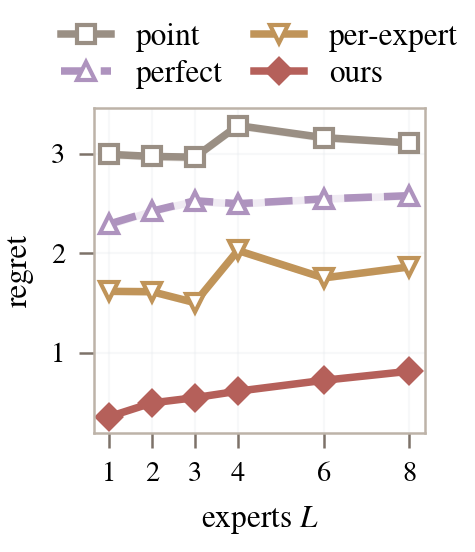}\caption{Regret}\end{subfigure}\hspace{0.6em}
\begin{subfigure}[t]{0.239\linewidth}\centering\includegraphics[width=\linewidth]{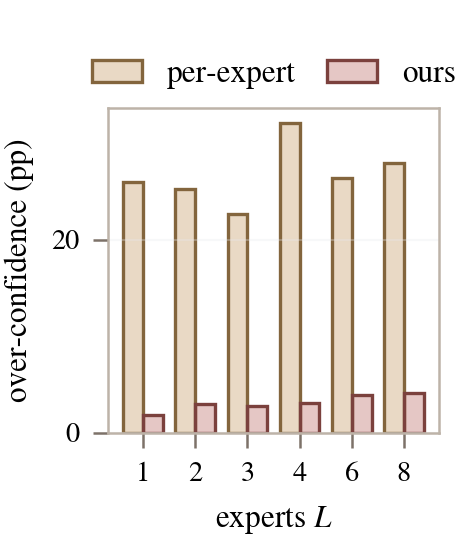}\caption{Over-confidence}\end{subfigure}

\caption{Chains of $L$ heterogeneous experts.}\label{fig:chain}
\end{figure}

Does the mechanism survive longer chains of experts? We build chains of up to eight alternating neural and program experts, each locally accurate, with a hidden per-unit perturbation on every mechanism and an undocumented sensor on every connection (Figure~\ref{fig:chain}). Point composition stays at the level Theorem~\ref{thm:point} predicts at every depth, with learned or perfect interfaces. Composing the per-edge calibrated errors keeps regret low with no joint data at any depth, growing slowly because the safety margin worth paying for grows with the accumulated uncertainty. Per-expert residuals miss what lives on the connections, and their chosen plans fail often while predicting almost no failures.

\begin{figure}[!htbp]
\centering\includegraphics[width=0.273\linewidth]{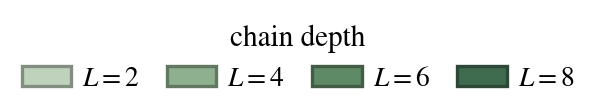}\\[2pt]
\begin{subfigure}[t]{0.315\linewidth}\centering\includegraphics[width=\linewidth]{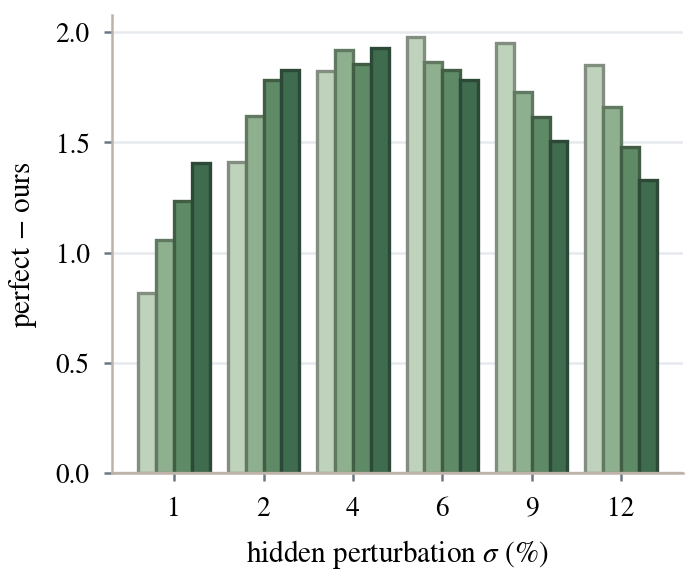}\caption{}\end{subfigure}\hspace{0.6em}
\begin{subfigure}[t]{0.315\linewidth}\centering\includegraphics[width=\linewidth]{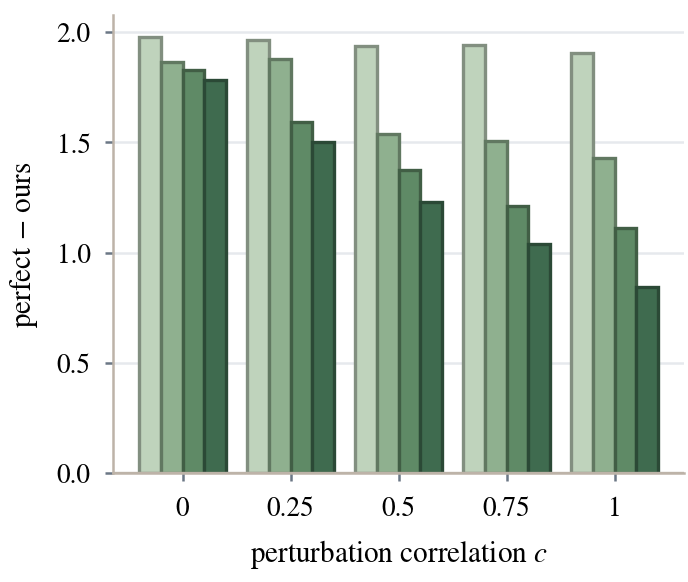}\caption{}\end{subfigure}\hspace{0.6em}
\begin{subfigure}[t]{0.315\linewidth}\centering\includegraphics[width=\linewidth]{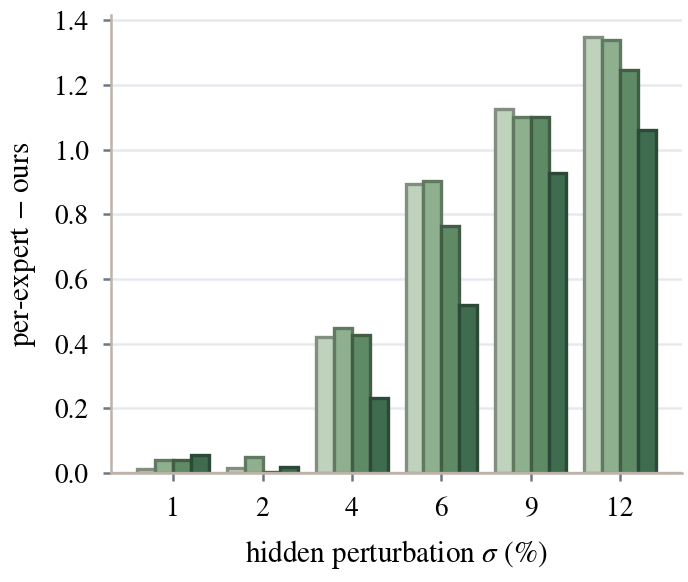}\caption{}\end{subfigure}

\caption{Regret of a baseline minus that of ours on synthetic chains. (a) Against the perfect interface, over chain length and perturbation size $\sigma$. (b) As (a), over perturbation correlation $c$ ($\sigma=6\%$). (c) Against per-expert residuals.}\label{fig:chaingrid}
\end{figure}

\paragraph{Hidden perturbations.} To test how the size and correlation of the connection errors affect our advantage, we construct both on synthetic chains. Because the chains are synthetic, the simulator gives the true value of each edge as $y_e=(1+\delta_{u,j})\,f_j(\cdot)$, where $f_j$ is the true response of mechanism $j$, which expert $F_j$ learns from unperturbed local data. The hidden perturbation $\delta_{u,j}$ is normal with mean 0 and standard deviation $\sigma$, enters the input of no expert or interface, and has correlation $c$ between the edges of the same unit, so $C_{ee'}=c$. With $c=0$ the perturbations of different edges are independent, and with $c=1$ they are identical across all edges of a unit. Figure~\ref{fig:chaingrid} plots the regret of a baseline minus that of ours over the chain length $L$ (the number of experts) and $\sigma$ or $c$.

With $c=0$, ours beats the perfect-interface point composer in every cell and seed, most at intermediate $\sigma$ (Figure~\ref{fig:chaingrid}a). For small $\sigma$ search finds little error to exploit, and for large $\sigma$ both methods can only choose cautious plans. Against per-expert residuals, the two tie when $\sigma$ is as small as the experts' own error, and ours leads clearly for larger $\sigma$, because per-expert residuals fit only each expert's own error (Figure~\ref{fig:chaingrid}c). Figure~\ref{fig:chaingrid}b fixes $\sigma=6\%$ and raises $c$, while ours still samples with $C=I$, because the pairwise datasets of different edges share no units and $c$ cannot be observed. The advantage shrinks with $c$ and $L$ but stays positive. Calibrating connection errors is therefore necessary whenever unobservable per-unit perturbations exist, and even when their correlation is ignored it still beats a perfect interface.

\paragraph{A pixel world model.} Does the method extend to high-dimensional learned states? We connect a world model trained from $64{\times}64$ MuJoCo frames without state labels, through its 64-dimensional latent, to a program that computes a stopping distance, with friction and the program's gain hidden. Our method cuts regret to about a third of point composition (Table~\ref{tab:pixel}), whereas the true dynamics at nominal parameters, an ensemble of interfaces and an ensemble with a disagreement penalty do not help. The residual here is large and dominated by what the latent does not encode. Our level-binned error distribution captures this, so it beats PETS and nearly removes the over-confidence of the chosen plan (Table~\ref{tab:main}). Per-expert residuals are fitted on the experts' own data, which lack the hidden variation, and fall behind ours.

\begin{table}[t]
\centering\small
\caption{Regret of a pixel world model connected to a fitted program.}\label{tab:pixel}
\begin{fittab}\begin{tabular}{lcl}
\toprule
\rowcolor{headrow}Method & Regret & $\Delta$ vs.\ ours \\
\midrule
Point & 2.849 & $+1.933${\scriptsize$\pm$0.06} \\
Nominal dynamics & 2.727 & $+1.811${\scriptsize$\pm$0.06} \\
Ensemble & 2.246 & $+1.330${\scriptsize$\pm$0.05} \\
Per-expert & 1.028 & $+0.112${\scriptsize$\pm$0.03} \\
PETS (65) & 1.035 & $+0.119${\scriptsize$\pm$0.02} \\
\rowcolor{oursrow}\textbf{Ours} & \textbf{0.916} & --- \\
\bottomrule
\end{tabular}\end{fittab}
\end{table}

\subsection{Ensemble baselines on the EV depot and on chains}\label{sec:strong}

Does the comparison of uncertainty-aware baselines in Table~\ref{tab:strongmain} carry over to the EV depot and to chains of two to eight experts (Table~\ref{tab:strong2})? Every method uses the same number of particles, 80 on the EV depot with 5 grid surrogates and 35 on the chains with 5 bootstrap interfaces per edge. Ensembles alone stay at the level of point composition, and penalising the ensemble by the disagreement of its members leaves it unchanged. PETS ties with ours on the EV depot and on short chains and falls significantly behind on longer chains, where more connection error accumulates.

\begin{table}[t]
\centering\small
\caption{Ensemble baselines on the EV depot and on synthetic chains.}\label{tab:strong2}
\begin{fittab}\begin{tabular}{lcccc}
\toprule
\rowcolor{headrow}Method & EV depot, MLP expert & Chain, $L{=}2$ & Chain, $L{=}4$ & Chain, $L{=}8$ \\
\midrule
Point & 0.355 & 2.796 & 3.318 & 3.200 \\
Ensemble & 0.354 & 2.690 & 3.213 & 3.088 \\
PETS & \textbf{0.228} & \textbf{0.463} & 0.644 & 0.861 \\
\rowcolor{oursrow}\textbf{Ours} & \textbf{0.228} & 0.470 & \textbf{0.617} & \textbf{0.828} \\
PETS $-$ ours & \textcolor{gray}{$0.000${\scriptsize$\pm$0.01}} & \textcolor{gray}{$-0.007${\scriptsize$\pm$0.01}} & $+0.027${\scriptsize$\pm$0.03} & $+0.033${\scriptsize$\pm$0.02} \\
\bottomrule
\end{tabular}\end{fittab}
\end{table}

\FloatBarrier
\section{Real systems}\label{app:real}
\subsection{A real two-stage production line}\label{sec:real}

Does the failure caused by search appear on real data, and would a better interface fix it? We test both on a real two-stage production line \citep{supergus2020msf} with 10{,}720 products. A neural expert predicts the stage-1 measurements from raw-material and machine variables, and a linear expert predicts one stage-2 measurement from them. The two experts are fitted on disjoint two-minute blocks, and test products provide only raw inputs. The planner decides whether to accept each product, which is in tolerance if its measurement deviates from the setpoint by no more than a tolerance covering 80\% of the training products. Accepting a product earns 1 if it is in tolerance and $-4$ otherwise. The four rows of Table~\ref{tab:realmfg} are four stage-2 measurements, each a separate screening task. Of the products that point composition accepts, 6--18\% fail while it predicts none, so it is over-confident by 6--18 points. A perfect interface, fed the measured stage-1 values, barely changes either number, so the failure does not come from the interface. Composing the calibrated errors of both stages lowers the over-confidence to 0.5--4.8 points, roughly halves the realised failure rate and gives the highest return in every task.

\begin{table}[t]
\centering\small
\caption{Failure rate, over-confidence and return of each measurement on the real two-stage production line.}\label{tab:realmfg}
\begin{fittab}\begin{tabular}{lccccccccc}
\toprule
\rowcolor{headrow}& \multicolumn{3}{c}{Failure rate (\%) $\downarrow$} & \multicolumn{3}{c}{Over-confidence (pp) $\to0$} & \multicolumn{3}{c}{Return $\uparrow$} \\ \cmidrule(lr){2-4}\cmidrule(lr){5-7}\cmidrule(lr){8-10} \rowcolor{headrow} Measurement & Point & Perfect if. & \textbf{Ours} & Point & Perfect if. & \textbf{Ours} & Point & Perfect if. & \textbf{Ours} \\
\midrule
3 & 6.5 & 6.8 & \textbf{2.3} & $+6.5$ & $+6.8$ & $\mathbf{+0.5}$ & 0.50 & 0.50 & \textbf{0.58} \\
5 & 15.2 & 14.3 & \textbf{6.8} & $+15.2$ & $+14.3$ & $\mathbf{+3.4}$ & 0.20 & 0.23 & \textbf{0.42} \\
11 & 12.3 & 12.1 & \textbf{7.6} & $+12.3$ & $+12.1$ & $\mathbf{+1.2}$ & 0.36 & 0.36 & \textbf{0.49} \\
13 & 17.6 & 17.2 & \textbf{7.4} & $+17.6$ & $+17.2$ & $\mathbf{+4.8}$ & 0.11 & 0.13 & \textbf{0.41} \\
\bottomrule
\end{tabular}\end{fittab}
\end{table}

\subsection{Turbine pairs at Kelmarsh}\label{sec:realwind}

\begin{figure}[!htbp]
\centering\includegraphics[width=0.911\linewidth]{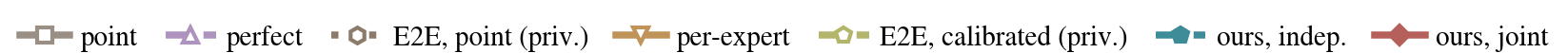}\\[2pt]
\includegraphics[width=0.395\linewidth]{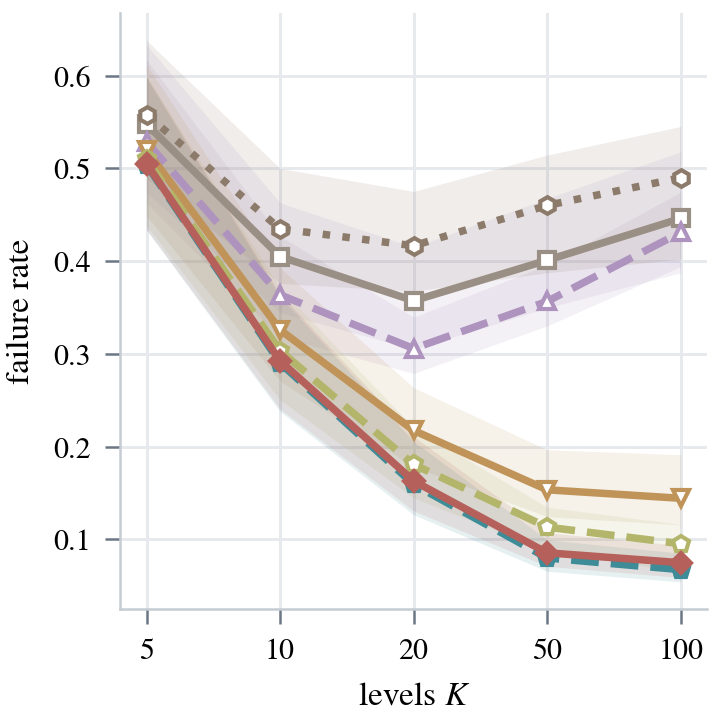}

\caption{Failure rate against the number of commitment levels $K$ on the four Kelmarsh turbine pairs.}\label{fig:realwind}
\end{figure}

Figure~\ref{fig:density}b shows the search effect on turbine pairs at the Kelmarsh wind farm, and this section analyses the failure rate and compares the calibrated composers. On one year of 10-minute SCADA records \citep{plumley2025kelmarsh}, we compose two experts for each of four upstream--downstream turbine pairs. One is a neural interface that maps the upstream turbine's wind speed, turbulence and direction to the downstream nacelle wind speed. The other is a logistic power-curve program. The two are fitted on disjoint random days, and test days use only upstream measurements. The planner commits one of $K$ power levels $c$ and earns $c$ if the realised power reaches it and $-2c$ otherwise. Figure~\ref{fig:realwind} is the full version of Figure~\ref{fig:motiv_b}, with all methods and $K$ from 5, showing the realised failure rate only. As the commitment grid gets finer, every method that plans on point predictions, even with privileged information, keeps a failure rate of 30--50\%, whereas every method with an error distribution fails less and less, and composing the connection errors fails least, at about 7\%. At $K{=}50$ (Table~\ref{tab:realwind}), composing the errors of both connections beats per-expert residuals on the power curve on all four pairs and also beats a privileged end-to-end network trained on joint data with calibrated residuals. The two connections' residuals are negatively correlated on shared days, because an under-predicted wind tends to come with power above the curve, so the joint distribution lowers regret further on every pair. These comparisons hold under the variants of Section~\ref{app:windrobust}.

\begin{table}[t]
\centering\small
\caption{Regret of the power commitment with $K{=}50$ levels on the four Kelmarsh turbine pairs. $^\dagger$Privileged.}\label{tab:realwind}
\begin{fittab}\begin{tabular}{lcccccc}
\toprule
\rowcolor{headrow}Pair & Point & Perfect if. & Per-expert & Ours, indep. & \textbf{Ours, joint} & E2E cal.$^\dagger$ \\
\midrule
KWF1$\to$3 & 0.658 & 0.641 & 0.295 & 0.268 & \textbf{0.264} & 0.273 \\
KWF2$\to$3 & 0.687 & 0.622 & 0.288 & 0.252 & \textbf{0.248} & 0.257 \\
KWF4$\to$6 & 0.597 & 0.532 & 0.255 & 0.212 & \textbf{0.210} & 0.217 \\
KWF5$\to$6 & 0.653 & 0.558 & 0.294 & 0.235 & \textbf{0.232} & 0.242 \\
All pairs & 0.649 & 0.588 & 0.283 & 0.242 & \textbf{0.238} & 0.247 \\
\bottomrule
\end{tabular}\end{fittab}
\end{table}

\subsection{Longer chains on three farms}\label{app:winddepth}
\begin{figure}[!htbp]
\centering
\includegraphics[width=0.590\linewidth]{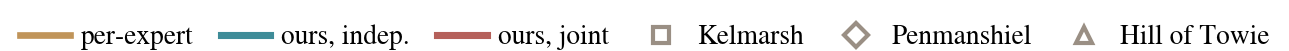}\\[2pt]
\begin{subfigure}[t]{0.231\linewidth}\centering\includegraphics[width=\linewidth]{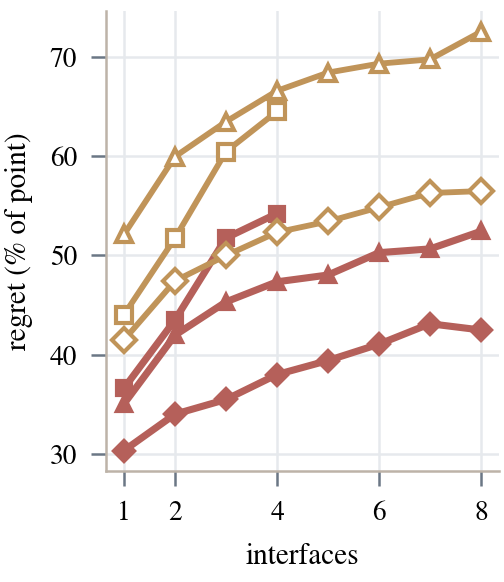}\caption{}\end{subfigure}\hspace{0.6em}
\begin{subfigure}[t]{0.231\linewidth}\centering\includegraphics[width=\linewidth]{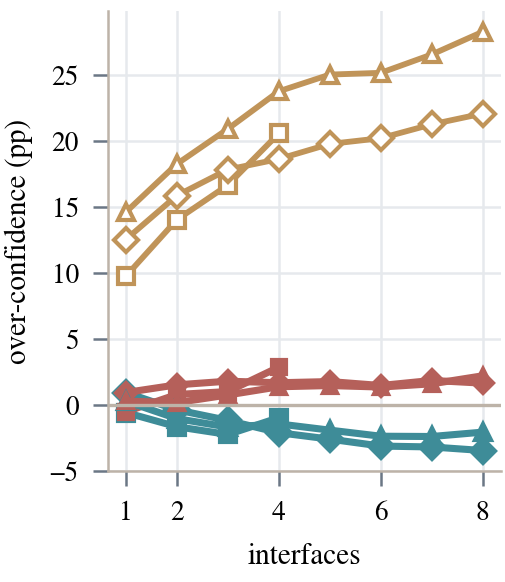}\caption{}\end{subfigure}\hspace{0.6em}
\begin{subfigure}[t]{0.231\linewidth}\centering\includegraphics[width=\linewidth]{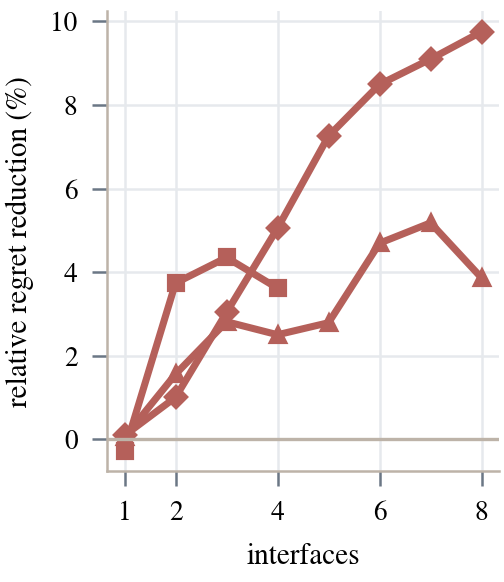}\caption{}\end{subfigure}\hspace{0.6em}
\begin{subfigure}[t]{0.241\linewidth}\centering\includegraphics[width=\linewidth]{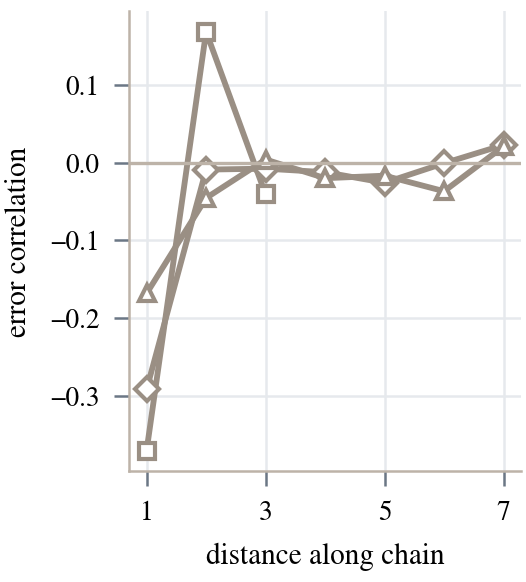}\caption{}\end{subfigure}

\caption{Chains of different lengths on three wind farms. (a) Regret relative to point composition. (b) Over-confidence. (c) Relative regret reduction of the joint over independent distributions. (d) Correlation of interface errors against distance along the chain.}\label{fig:winddepth}\label{fig:twofarms}\label{fig:deepchain}\label{fig:thirdfarm}
\end{figure}

The more learned interfaces are chained in front of a target turbine, the more errors accumulate. To test whether the advantage of our method holds under this accumulation and transfers to other farms, we put up to four interfaces in front of fixed targets at Kelmarsh, which has only six turbines, and up to eight at Penmanshiel and at Hill of Towie \citep{penmanshiel2022data,clerc2026hilloftowie}, whose turbines come from another manufacturer. Every connection is fitted on its own days and the test days stay fixed, so depth is the only change (Figure~\ref{fig:winddepth}).

Figure~\ref{fig:winddepth}a compares the regret of per-expert residuals and of our method (joint distribution) relative to point composition. On every farm and at every depth, our method stays below per-expert residuals, and the gap widens as interfaces are added. At Hill of Towie, for example, per-expert residuals rise from 52\% to 73\% between one and eight interfaces, whereas our method rises from 35\% to 52\%. Both curves rise with depth, so the advantage over point composition shrinks for both, but faster for per-expert residuals.

Per-expert residuals fall behind with depth because they fit only each expert's own error. The missing connection error accumulates with every interface, so their over-confidence climbs to more than 20 points (Figure~\ref{fig:winddepth}b). Our method composes the connection errors and stays close to calibrated at every depth. The joint distribution stays within 3 points, whereas independent distributions turn slightly cautious with depth.

To test whether modelling the dependence between interface errors lowers regret further, we plan on the same chains with independent and with joint distributions and report by how many percent the joint distribution lowers the regret, which we call the relative regret reduction (Figure~\ref{fig:winddepth}c). With one interface there is no dependence to model and the two coincide. The advantage of the joint distribution grows with the number of interfaces and approaches 10\% with eight interfaces at Penmanshiel. Modelling the dependence between interfaces thus pays off more the deeper the chain.

To explain why independent distributions turn cautious with depth in Figure~\ref{fig:winddepth}b and why the joint distribution gains with depth in Figure~\ref{fig:winddepth}c, we estimate the correlation matrix $C$ of interface errors on the training days shared by the pairwise datasets. Numbering the interfaces $1,\dots,|E|$ along the chain, Figure~\ref{fig:winddepth}d plots the mean correlation of interfaces $j$ positions apart, $\bar C_j=\frac{1}{|E|-j}\sum_{e=1}^{|E|-j}C_{e,e+j}$. On all three farms, errors of neighbouring interfaces are negatively correlated, and interfaces further apart are nearly uncorrelated (the shorter Kelmarsh chains give a noisier estimate two positions apart). Neighbouring interfaces share the measurement of the turbine between them, and an error in this measurement enters the error of the earlier interface with one sign and that of the later interface with the opposite sign. The negative correlation lets errors partly cancel along the chain, but independent distributions simply add them up and so overestimate the risk. This dependence can be estimated from pairwise data before any planning.

\subsection{Robustness of the wind-farm comparison}\label{app:windrobust}

The turbine-pair comparison of Appendix~\ref{sec:realwind} rests on three settings, the miss penalty, the number of bins in the error distribution and the day split. To test whether the conclusion depends on these choices, we vary each in turn (Table~\ref{tab:windrobust}). The miss penalty is the loss when the realised power falls short of the commitment $c$. It is $2c$ in the main setting, and we change it to $c$ and $4c$. The number of bins goes from 4 in the main setting to 2, 8 and 16. The temporal hold-out tests on the last 30\% of the year's days. In every variant, our method has the lowest regret and its over-confidence stays within 1.5 points, whereas that of per-expert residuals is about 10 points. A harsher penalty makes over-confidence more costly, so the regret of point composition grows from two to four times that of our method, even with a perfect interface. The number of bins barely matters. The conclusion on turbine pairs therefore does not depend on these settings.

\begin{table}[t]
\centering\small
\caption{Settings varied on the four Kelmarsh turbine pairs ($K{=}50$).}\label{tab:windrobust}
\begin{fittab}\begin{tabular}{lccccccc}
\toprule
\rowcolor{headrow} & \multicolumn{4}{c}{Regret} & \multicolumn{3}{c}{Over-confidence (pp) $\to0$} \\ \cmidrule(lr){2-5}\cmidrule(lr){6-8} \rowcolor{headrow} \multirow{-2}{*}{Variant} & Point & Perfect if. & Per-expert & \textbf{Ours} & Point & Per-expert & \textbf{Ours} \\
\midrule
Miss penalty $1c$ & 0.440 & 0.394 & 0.241 & \textbf{0.220} & $+40$ & $+11$ & $-0.6$ \\
Miss penalty $4c$ & 1.067 & 0.975 & 0.348 & \textbf{0.267} & $+40$ & $+9$ & $+1.1$ \\
2 bins per distribution & 0.649 & 0.588 & 0.286 & \textbf{0.243} & $+40$ & $+10$ & $+0.5$ \\
8 bins per distribution & 0.649 & 0.588 & 0.281 & \textbf{0.240} & $+40$ & $+10$ & $-0.5$ \\
16 bins per distribution & 0.649 & 0.588 & 0.279 & \textbf{0.239} & $+40$ & $+10$ & $-0.9$ \\
Temporal hold-out & 0.689 & 0.620 & 0.296 & \textbf{0.255} & $+39$ & $+9$ & $-1.5$ \\
\bottomrule
\end{tabular}\end{fittab}
\end{table}

To rule out that the choice of targets or chain geometry drives the deep-chain result of Appendix~\ref{app:winddepth}, each of 14 turbines on each of two farms serves as a target in turn, with eight interfaces in front of it, chained either through the nearest turbines or through the same turbines in random order (Table~\ref{tab:randchain}). Under both chain geometries, the joint distribution has a win rate of at least 95\% against every baseline and its over-confidence stays within 2 points, whereas that of per-expert residuals reaches 21 to 28 points. The conclusion therefore does not depend on the choice of targets or chain geometry.

\begin{table}[t]
\centering\small
\caption{Chains of eight interfaces with every turbine as a target. Win rate: share of cases in which the joint distribution has lower regret than the baseline.}\label{tab:randchain}
\begin{fittab}\begin{tabular}{llcccccc}
\toprule
\rowcolor{headrow} & & \multicolumn{3}{c}{Win rate (\%)} & \multicolumn{3}{c}{Over-confidence (pp) $\to0$} \\
\cmidrule(lr){3-5}\cmidrule(lr){6-8}
\rowcolor{headrow} \multirow{-2}{*}{Farm} & \multirow{-2}{*}{Chain} & point & per-expert & indep.\ ($\ge$2) & point & per-expert & joint \\
\midrule
Penmanshiel & nearest & 100.0 & 99.1 & 97.8 & $+42$ & $+21$ & $+1$ \\
Penmanshiel & random & 100.0 & 96.1 & 98.6 & $+40$ & $+21$ & $+1$ \\
Hill of Towie & nearest & 100.0 & 100.0 & 95.9 & $+45$ & $+28$ & $+2$ \\
Hill of Towie & random & 99.8 & 95.2 & 99.0 & $+43$ & $+28$ & $+1$ \\
\bottomrule
\end{tabular}\end{fittab}
\end{table}

\FloatBarrier
\section{Dependent connections of either sign}\label{app:dep}
\subsection{Synthetic chains}\label{sec:joint}

Proposition~\ref{prop:ident} states that the dependence between connections is identifiable once pairwise datasets share some units. To test how much overlap this requires, we let the hidden perturbations of all edges of a synthetic chain of eight experts share a common correlation and compare three data designs with the same data per connection. In the first (Independent), every pairwise dataset uses its own units, which by Proposition~\ref{prop:imposs} cannot reveal the dependence, so only independent distributions can be composed. In the second (Full overlap), every unit runs every pairwise dataset. In the third (Cycle design), every unit enters only two pairwise datasets, paired along a cycle with one chord, and a one-factor model completes the covariance. Table~\ref{tab:jointchain} also reports two privileged references, point composition with perfect interfaces (Perfect) and the joint distribution with the true correlation (True corr.). At every correlation, Cycle design matches Full overlap and True corr.\ in regret, and it costs almost nothing when there is no dependence. Two pairwise datasets per unit therefore suffice to estimate the dependence.

\begin{table}[t]
\centering\small
\caption{Regret on chains of 8 experts whose hidden perturbations share a common correlation. $^\dagger$Privileged.}\label{tab:jointchain}
\begin{tabular}{lccccc}
\toprule
\rowcolor{headrow} & & & \multicolumn{3}{c}{Joint distribution} \\ \cmidrule(lr){4-6} \rowcolor{headrow} \multirow{-2}{*}{Correlation} & \multirow{-2}{*}{Perfect$^\dagger$} & \multirow{-2}{*}{Independent} & Full overlap & \textbf{Cycle design} & True corr.$^\dagger$ \\
\midrule
0 & 2.595 & 0.856 & 0.869 & \textbf{0.839} & 0.853 \\
0.25 & 2.782 & 1.220 & 1.146 & \textbf{1.134} & 1.153 \\
0.5 & 2.871 & 1.531 & 1.309 & \textbf{1.305} & 1.306 \\
0.75 & 2.907 & 1.791 & \textbf{1.440} & 1.450 & 1.443 \\
1 & 2.934 & 1.942 & 1.570 & \textbf{1.556} & 1.558 \\
\bottomrule
\end{tabular}
\end{table}

\subsection{Real chains and fan-outs}\label{app:depreal}
\begin{figure}[!htbp]
\centering\includegraphics[width=0.507\linewidth]{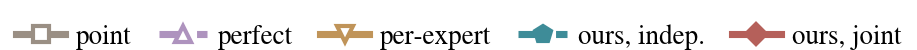}\\[2pt]
\begin{subfigure}[t]{0.380\linewidth}\centering\includegraphics[width=\linewidth]{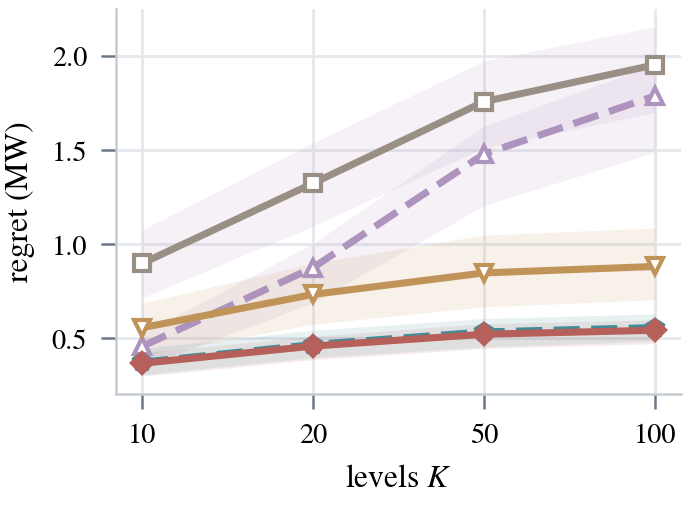}\caption{}\end{subfigure}\hspace{0.6em}
\begin{subfigure}[t]{0.376\linewidth}\centering\includegraphics[width=\linewidth]{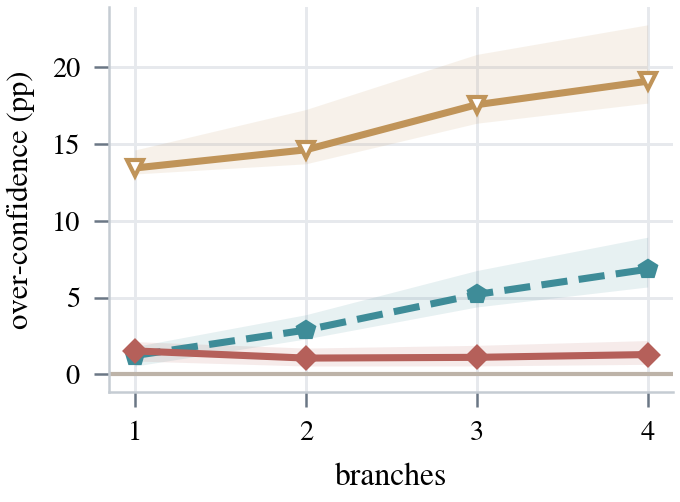}\caption{}\end{subfigure}

\caption{Real fan-outs on the Penmanshiel wind farm. (a) Regret against the number of commitment levels $K$ with two branches. (b) Over-confidence against the number of branches.}\label{fig:fanout}
\end{figure}

On chains, errors of neighbouring interfaces are negatively correlated (Appendix~\ref{app:winddepth}). A fan-out has a different structure. One observed turbine predicts several neighbouring turbines at once, and the branches see the same local weather, so their errors are positively correlated. To test whether our method still works on this structure, we build fan-outs at Penmanshiel. The observed turbine predicts the wind speed of nearby turbines through learned interfaces, their power curves convert it into power, and the planner commits to the total power (Figure~\ref{fig:fanout}).

Figure~\ref{fig:fanout}a shows the regret against the number of commitment levels $K$ with two branches. As $K$ grows, the regret of point composition rises fastest, even with perfect interfaces, whereas our method stays lowest throughout. Search thus amplifies composition errors on fan-outs as well. Figure~\ref{fig:fanout}b shows the over-confidence against the number of branches. The more branches, the more positively correlated errors add up, so independent distributions become increasingly over-confident, whereas the joint distribution stays close to calibrated. Point composition and perfect interfaces are over-confident by about 40 points, beyond the range of the figure, and are not drawn. Modelling the correlation between branches is thus essential on fan-outs.

\FloatBarrier
\section{Design choices and pairwise data coverage}\label{app:design}\label{sec:pairwise}
\begin{figure}[!htbp]
\centering
\includegraphics[width=0.321\linewidth]{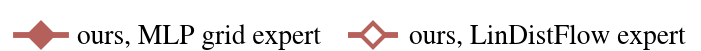}\\[2pt]
\begin{subfigure}[t]{0.232\linewidth}\centering\includegraphics[width=\linewidth]{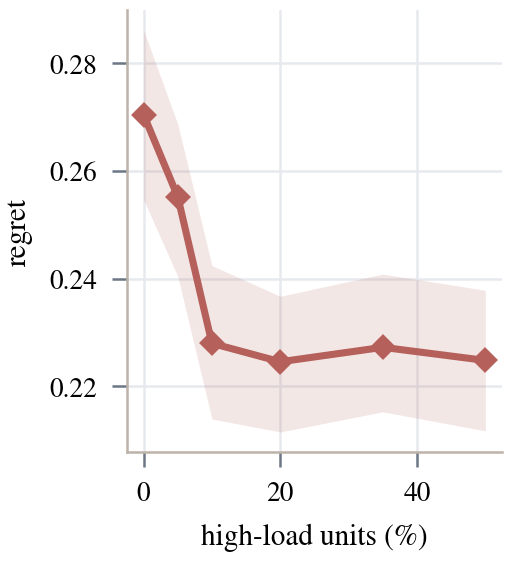}\caption{}\end{subfigure}\hspace{0.6em}
\begin{subfigure}[t]{0.232\linewidth}\centering\includegraphics[width=\linewidth]{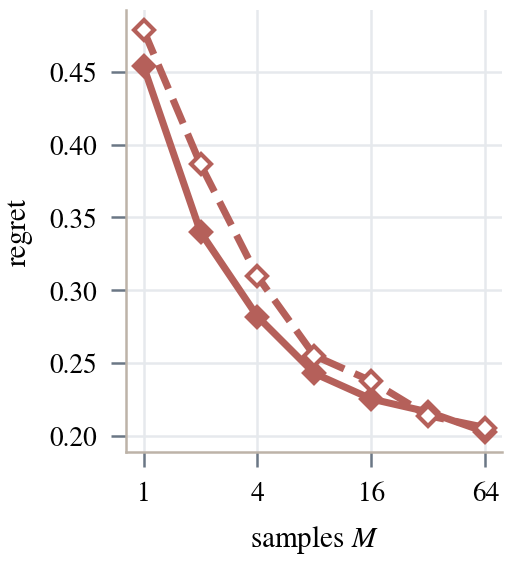}\caption{}\end{subfigure}\hspace{0.6em}
\begin{subfigure}[t]{0.232\linewidth}\centering\includegraphics[width=\linewidth]{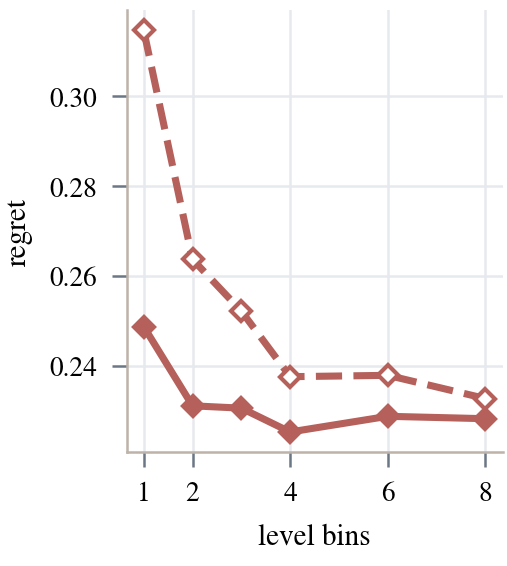}\caption{}\end{subfigure}\hspace{0.6em}
\begin{subfigure}[t]{0.237\linewidth}\centering\includegraphics[width=\linewidth]{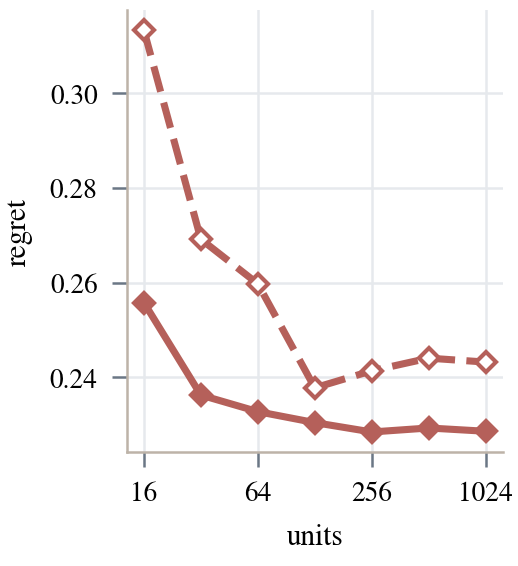}\caption{}\end{subfigure}

\caption{Pairwise data coverage and design choices on the EV depot. (a) Regret against the share of high-load units in the pairwise dataset, with the MLP grid expert. (b--d) Regret against the number of Monte Carlo samples per plan, level bins and pairwise units.}\label{fig:coverage}\label{fig:knobs}
\end{figure}

This section tests how sensitive the method is to its own settings and to how the pairwise data are collected. On the EV depot, we vary one setting at a time (Figure~\ref{fig:knobs}), namely the share of high-load units in a 600-unit grid$\to$charger pairwise dataset, the number of Monte Carlo samples per plan, the number of level bins of the error distribution and the number of pairwise units. A share of about 10\% high-load units already brings regret down to the level of higher coverage, so the coverage that Theorem~\ref{thm:pairwise} requires is cheap to satisfy. More samples lower regret, but a single sample is worse than point composition, so the gain comes from the expectation over the calibrated distribution rather than from injecting noise. The number of bins saturates at about four, and the number of pairwise units at about a hundred. In logistics, a decision with the default 16 samples takes about 5 milliseconds on one GPU, about five times as long as point composition, and calibrating the error distributions is a one-off cost of about 6 minutes. The method therefore needs no delicate tuning.

\FloatBarrier
\section{Limitations and scope}\label{app:limits}
Unexecuted plans can be scored only where the ground truth is known, so most of our evaluation uses simulated domains, namely logistics, chains, drone tasks, a pixel world model and an EV depot whose ground truth comes from an external power-flow simulator. On real systems, we evaluate decisions whose outcomes were measured, such as product screening and power commitments. The error distribution of each connection is binned by the predicted level, and richer conditional distributions are a natural extension. Our results also indicate that stronger search makes calibrated composition more necessary, and testing this over larger plan spaces is left to future work.

\end{document}